\documentclass[letterpaper]{article} 
\usepackage{aaai2027}  
\usepackage[hyphens]{url}  
\usepackage{graphicx} 
\usepackage{natbib}  
\usepackage{caption} 
\usepackage{times}  
\usepackage{helvet}  
\usepackage{courier}  
\usepackage{soul}
\usepackage{multirow}
\usepackage{amsmath}
\usepackage{amssymb}
\usepackage{makecell}
\usepackage{booktabs}
\usepackage[T1]{fontenc}

\usepackage{minitoc}
\usepackage{amsmath}
\usepackage{enumitem}
\usepackage{amssymb}
\usepackage{ifthen}
\usepackage{etoolbox}
\usepackage{multirow}       
\usepackage{rotating}       
	\usepackage{tabularx}
	\newcolumntype{Y}{>{\centering\arraybackslash}X}
	\usepackage{subcaption}
	\usepackage{graphicx} 
	\usepackage{comment}
	\usepackage{etoc}
	\usepackage[table]{xcolor}
	\usepackage{algpseudocode}
	\usepackage{algorithm}
	\usepackage{etoc}
	\usepackage[most]{tcolorbox}
	\usepackage{listings}
	\usepackage{ragged2e}
	
	\definecolor{highlightblue}{RGB}{187, 222, 251}
	
	\newtcolorbox{promptbox}[1][]{
		sharp corners,
		enhanced,
		colback=gray!3!white,    
		colframe=gray!60!black,   
		boxrule=0.5pt,
		left=8pt,
		right=8pt,
		top=8pt,
		bottom=8pt,
		fontupper=\fontfamily{cmss}\selectfont\small, 
		title=#1,
		coltitle=black,           
		colbacktitle=gray!15!white, 
		fonttitle=\bfseries\small,
		attach title to upper,
		after title={\par\smallskip\hrule\smallskip}, 
	}
	\definecolor{highlightblue}{RGB}{230, 240, 255}
	\definecolor{highlightred}{RGB}{255, 230, 230}

\usepackage{algorithm}

\usepackage{newfloat}
\usepackage{listings}
\DeclareCaptionStyle{ruled}{labelfont=normalfont,labelsep=colon,strut=off} 
\floatstyle{ruled}
\newfloat{listing}{tb}{lst}{}
\floatname{listing}{Listing}

\usepackage{booktabs}

\title{Beyond Debate Collapse: Evidential Aggregation in Multi-Agent Debate under Epistemic Uncertainty}
\author{
	Zituo Li\textsuperscript{\rm 1}, 
	Jianbin Sun\textsuperscript{\rm 1}\corresponding, 
	Guangzhou Chen\textsuperscript{\rm 1}, 
	Qi Song\textsuperscript{\rm 1}, 
	Kewei Yang\textsuperscript{\rm 1}, 
	Aitor Soroa\textsuperscript{\rm 2},
	Eneko Agirre\textsuperscript{\rm 2} 
}
\affiliations{
	\textsuperscript{\rm 1}College of Systems Engineering, National University of Defense Technology, China\\
	\textsuperscript{\rm 2}HiTZ Center, University of the Basque Country (EHU), Spain\\
	\{lizituonudt, sunjianbin, chen\_gz, songqi, kayyang27\}@nudt.edu.cn,
	\{a.soroa, e.agirre\}@ehu.eus
}

\begin{document}

\maketitle

\begin{abstract}
	Multi-agent debate (MAD) has emerged as a powerful paradigm for enhancing the reasoning capabilities of large language models. However, existing methods mainly rely on heuristic aggregation, implicitly assuming that majority agreement indicates correctness. This assumption fails to hold in \textit{\textbf{majority-incorrect}} scenarios, where most agents initially support an incorrect answer, suppressing minority reasoning and driving premature convergence to incorrect consensus. We refer to this failure mode as \textit{\textbf{debate collapse}} and trace this vulnerability to scalar confidence scores, which cannot separately represent an agent's epistemic uncertainty and disagreements among agents. To address this issue, we propose EviMAD, the first training-free framework that reformulates multi-agent debate as evidential aggregation. Grounded in Dempster--Shafer Theory, EviMAD models agent beliefs as evidential mass functions to capture epistemic uncertainty and represents disagreements among agents as epistemic conflict. In addition, we introduce reliability calibration and trust evolution into multi-round interaction, enabling reliable evidential aggregation. Extensive experiments on six benchmarks demonstrate that EviMAD consistently outperforms state-of-the-art MAD baselines, achieving a 4.00\% average accuracy gain. Further analysis shows that EviMAD effectively mitigates debate collapse and progressively recovers from incorrect early majorities.
\end{abstract}


\section{Introduction}
Multi-agent debate (MAD) has recently gained attention as an effective framework for improving the reasoning reliability of large language models (LLMs)~\cite{liu2025breaking,tian2026multi,kaesberg2025voting}. By enabling iterative argument exchange among multiple agents, MAD is particularly effective for complex reasoning tasks~\cite{guo2024large,shi2025mitigating,du2024improving}. 


However, existing MAD frameworks often rely on heuristic aggregation, such as voting or consensus-based selection~\cite{wangself,lin2025enhancing}, which implicitly treats agreement as evidence of correctness. This assumption fails in \emph{\textbf{majority-incorrect(MI)}}  scenarios, where multiple agents share similar misconceptions. As a result, incorrect majority opinions may overwhelm correct minority reasoning signals, leading to premature convergence on erroneous consensus. We refer to this failure mode as \emph{\textbf{debate collapse}}, where multi-agent interaction degenerates into reinforcing the majority opinion rather than collective reasoning.

A central reason for debate collapse is that current aggregation methods lack a structured representation of uncertainty~\cite{pandey2026refine,zhu2026demystifying,zhang2025gam}. In many MAD frameworks, agent beliefs are compressed into scalar confidence scores over predefined candidate labels~\cite{choi2025debate,yi2025debate}. Such representations cannot explicitly distinguish an agent's epistemic uncertainty about its own reasoning from inter-agent disagreements. As a result, aggregation mechanisms may prematurely favor majority opinions, suppressing minority reasoning despite its potential correctness.

To mitigate this issue, we introduce \textbf{EviMAD}, the first framework to reformulate multi-agent debate as evidential aggregation under epistemic uncertainty. Inspired by Dempster--Shafer Theory (DST)~\cite{shafer1992dempster}, EviMAD adopts a restricted evidential representation that assigns belief mass to singleton hypotheses and an explicit ignorance state $\Theta$, enabling a principled distinction between inherent ignorance and epistemic conflict. By preserving uncertainty during evidential aggregation, EviMAD avoids premature consensus under insufficient evidence, thereby mitigating debate collapse and improving collective reasoning reliability.

Building on this framework, EviMAD introduces two complementary mechanisms to model the dynamics of multi-round interaction. First, a reliability calibration module adjusts each agent’s belief distribution by integrating external quality assessment with its historical reliability, redistributing unreliable mass toward an explicit uncertainty component. Second, a trust evolution strategy dynamically updates agent reliability based on their contribution to reducing collective uncertainty. Together, these mechanisms operate at different levels, enabling a transition from static voting to dynamic evidential aggregation.

We evaluate EviMAD on six benchmarks spanning knowledge-based question answering, logical reasoning, and hallucination detection. Experimental results show that EviMAD consistently outperforms strong MAD baselines, with particularly notable gains in scenarios where early majority opinions are incorrect. Further analysis indicates that explicit uncertainty modeling enables EviMAD to avoid premature consensus under insufficient evidence and progressively recover from incorrect early majorities during multi-round debate.

In summary, our main contributions are threefold:
\begin{itemize}
	\item We introduce a DST-inspired uncertainty-aware aggregation framework for multi-agent debate that explicitly preserves epistemic uncertainty during consensus formation.
	\item We introduce multi-round interaction through two complementary mechanisms, reliability calibration and trust evolution, enabling evidential aggregation under epistemic uncertainty.
	\item We demonstrate state-of-the-art performance on six benchmarks, show that EviMAD effectively mitigates debate collapse and recovers from erroneous early majority opinions. Ablation studies further show the value of all components.
\end{itemize}

\section{Related Work}

\textbf{Multi-Agent Debate Paradigm.}
MAD has emerged as an effective paradigm for enhancing the reasoning capabilities of LLM through iterative interaction. While early research utilized role-based diversification~\cite{liu2025breaking,long2025role,zhang2026dynamic} to foster divergent thinking, subsequent studies have introduced structured interaction mechanisms to stabilize the reasoning process~\cite{du2024improving,fan2026imad,liang2024encouraging}. These advancements include external knowledge retrieval to overcome cognitive islands~\cite{wang2025learning}, guided protocols for factual consistency~\cite{ma2025guided}, and memory management to mask erroneous historical data~\cite{tian2026multi}. Notably, the ACE framework~\cite{gu2026analyze} enables dynamic debate by adaptively composing discussion acts based on real-time context. Despite these improvements in interaction dynamics, existing frameworks remain constrained by the limitations of their final aggregation schemes. Representative methods~\cite{choi2025debate,wang2025mars,pitre2025consensagent} typically rely on heuristic consensus-seeking or prompt-based voting. Such designs implicitly assume that consensus aligns with correctness; \textit{however, this assumption often fails when agents share systematic biases or knowledge gaps, leading the collective to reinforce majority bias with a limited capacity for error rectification.}

\textbf{Uncertainty Modeling in Multi-Agent Debate.} While uncertainty quantification is essential for mitigating the phenomenon of debate collapse  \cite{zhu2026demystifying,zhang2025gam}, existing studies predominantly rely on isolated confidence scores. Conventional frameworks \cite{kaesberg2025voting, wangself,lin2025enhancing} typically assign a single static value to represent the certainty of each agent with respect to its output. Such approaches neglect the possibility of complete inherent ignorance or out-of-distribution scenarios. \textit{As a result, these scalar confidence scores fail to distinguish between internal uncertainty arising from individual reasoning and external conflict induced by disagreements among agents.} This limitation often results in the misinterpretation of informed dissent as arbitrary guessing \cite{tang2026value}. In addition, existing frameworks treat uncertainty as a post-hoc annotation rather than a dynamic signal and lack a principled approach to global evidential aggregation \cite{lin2025enhancing, pandey2026refine}. \textit{Moreover, these methods do not account for the dynamic evolution of trust} and therefore cannot adaptively adjust the reliability of each agent based on its contribution to resolving collective ambiguity.

\section{Method}
\label{Method}

\subsection{Framework of EviMAD}  

We reformulate multi-agent debate as an evidential aggregation process under epistemic uncertainty. Instead of directly aggregating scalar confidence scores, EviMAD models each agent's reasoning state as evidential beliefs and iteratively updates the global consensus through uncertainty-aware evidential aggregation. 

Formally, let $\Theta = \{y_1, y_2, \dots, y_k\}$ be the frame of discernment containing $k$ mutually exclusive decision hypotheses, and $\mathcal{A} = \{a_1, a_2, \dots, a_N\}$ denote a set of $N$ heterogeneous language agents. To model the dynamic evolution of reliability during collective decision-making, each agent $a_i$ is assigned a dynamic trust weight $w_i^{(t)} \in [0, 1]$ at iteration $t$.

\begin{figure*}[t]
	\centering
	\includegraphics[width=1\textwidth]{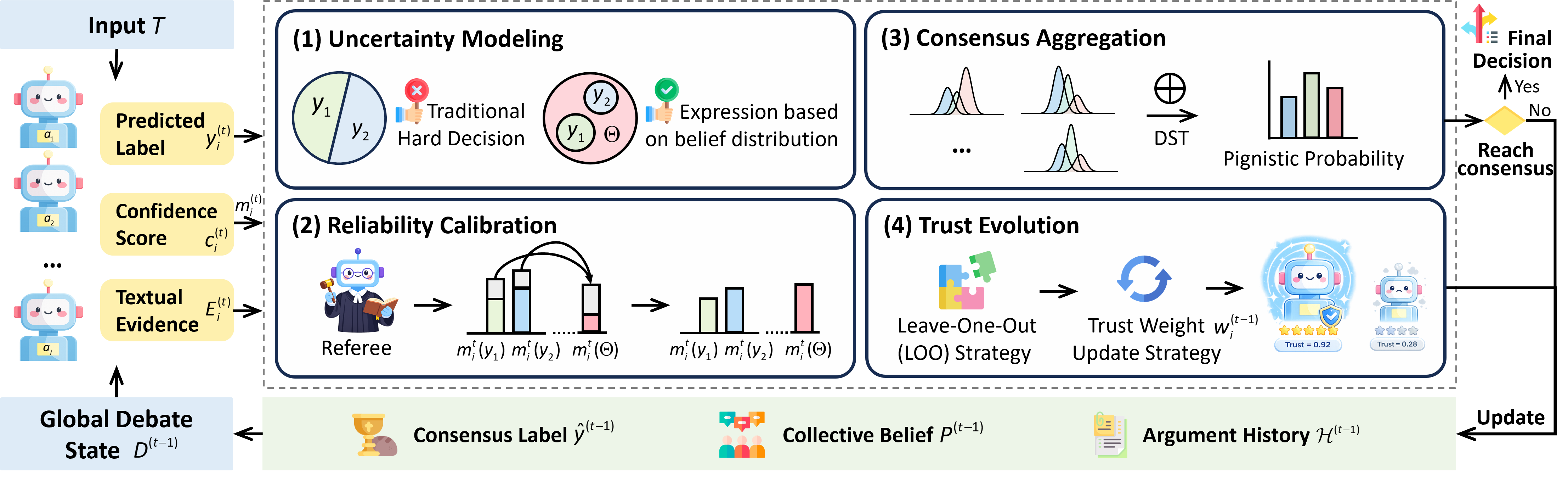}
	\caption{Framework of EviMAD.}
	\label{fig1}
\end{figure*}

As illustrated in Fig. \ref{fig1}, at each round $t$, EviMAD maintains a global debate state $D^{(t)} = \{\hat{y}^{(t)}, P^{(t)}, \mathcal{H}^{(t)}\}$, which is initialized as $D^{(0)} = \emptyset$. Here, $\hat{y}^{(t)}$, $P^{(t)}$, and $\mathcal{H}^{(t)}$ represent the consensus label, the collective pignistic probability distribution, and the argument history accumulated up to round $t$, respectively. At each round, EviMAD proceeds through four stages: (i) uncertainty modeling, (ii) reliability calibration, (iii) consensus aggregation, (iv) trust evolution. The debate terminates once all agents agree on the same prediction; otherwise, the updated global debate state is passed to the next round.

\subsection{Uncertainty Modeling}
\label{Epistemic Uncertainty Modeling}

EviMAD represents each agent's prediction as an evidential belief state rather than a scalar confidence score. At each round $t$, each agent $a_i$ receives the input $T$ together with the previous global debate state $D^{(t-1)}$ and predicts a confidence score for each candidate hypothesis in $\Theta$, along with supporting textual evidence $E_i^{(t)}$. These outputs are represented as the prediction tuple:
\begin{equation}
	\{y_i^{(t)}, \mathbf{c}_i^{(t)}, E_i^{(t)}\}
	=
	f_{a_i}(T,D^{(t-1)}),
\end{equation}
where
$\mathbf{c}_i^{(t)}
=
[c_{i,1}^{(t)},\ldots,c_{i,k}^{(t)}]$
denotes the confidence vector over all hypotheses in $\Theta$, and
$c_{i,j}^{(t)}\in[0,1]$
denotes the confidence assigned by agent $a_i$ to hypothesis $y_j$.
The prediction tuples generated by all agents are collected into the argument history
$\mathcal{H}^{(t)}$.

Inspired by DST, EviMAD adopts a restricted evidential representation that assigns belief mass only to singleton hypotheses and the full hypothesis space $\Theta$. We map each prediction tuple into a Basic Probability Assignment (BPA):
\begin{equation}
	m_i^{(t)}: 2^\Theta \rightarrow [0,1],
\end{equation}
where $2^\Theta$ denotes the power set of hypotheses, and only singleton hypotheses together with the full hypothesis space are assigned nonzero mass. Let $c_{i,j}^{(t)}$ denote the confidence assigned by agent $a_i$ to hypothesis $y_j$. The confidence scores are normalized such that $\sum_{j=1}^{k} c_{i,j}^{(t)} \leq 1$, and are mapped to the BPA as follows:
\begin{equation}
	\label{eq:bpa}
	m_i^{(t)}(X)=
	\begin{cases}
		c_{i,j}^{(t)}, & X = \{y_j\}, \\[2mm]
		1-\displaystyle\sum_{j=1}^{k} c_{i,j}^{(t)}, & X = \Theta, \\[2mm]
	\end{cases}
\end{equation}

The remaining belief mass is assigned to $\Theta$, explicitly representing epistemic uncertainty rather than forcing all belief to be committed to singleton hypotheses.

\subsection{Reliability Calibration}
\label{Evidence Reliability Calibration}

The initial BPAs are constructed from self-reported confidence scores. To improve the reliability of evidential aggregation, EviMAD calibrates the resulting mass functions by jointly considering two complementary signals: the agent's historical trust and the quality of its current reasoning evidence.

To estimate evidence quality, we introduce an independent referee language model $\mathcal{J}$, distinct from the debating agents, which evaluates the logical consistency and evidential validity of the generated rationale and assigns an evidence quality score:
\begin{equation}
	q_i^{(t)} = \mathcal{J}(T, E_i^{(t)}) \in [0,1].
\end{equation}

The evidence quality score is combined with the historical trust weight to produce a discounting factor:
\begin{equation}
	d_i^{(t)} = w_i^{(t-1)} \cdot q_i^{(t)}.
	\label{eq:discount}
\end{equation}

The calibrated mass function $\tilde{m}_i^{(t)}$ is then defined as:
\begin{equation}
	\begin{aligned}
		\tilde{m}_i^{(t)}(X) &= d_i^{(t)} m_i^{(t)}(X), \quad \forall X \subsetneq \Theta, \\
		\tilde{m}_i^{(t)}(\Theta) &= 1 - d_i^{(t)} \sum_{X \subsetneq \Theta} m_i^{(t)}(X).
	\end{aligned}
	\label{eq:discounted_mass}
\end{equation}

This transformation reduces the committed belief assigned to specific hypotheses and reallocates the discounted portion to the hypothesis space $\Theta$. 

\subsection{Consensus Aggregation}
\label{Consensus Aggregation and Collective Decision-Making}

After calibration, EviMAD recursively aggregates evidence from all agents using the Dempster rule of combination:
\begin{equation}
	m_{global}^{(t)} = \bigoplus_{i=1}^{N} \tilde{m}_i^{(t)}.
\end{equation}

For any two mass functions $m_1$ and $m_2$, the Dempster combination operator $\oplus$ is defined as:
\begin{equation}
	(m_1 \oplus m_2)(X) = \frac{1}{1-K} \sum_{B \cap C = X} m_1(B)m_2(C), \quad \forall X \neq \emptyset,
\end{equation}
where $B,C\subseteq\Theta$ denote the focal elements of $m_1$ and $m_2$, respectively, and the summation is taken over all pairs whose intersection equals $X$. The conflict coefficient is defined as
\begin{equation}
	K = \sum_{B \cap C = \emptyset} m_1(B)m_2(C)
\end{equation}
which explicitly measures the degree of evidential conflict among agents during aggregation. Unlike epistemic uncertainty represented by belief mass on $\Theta$, $K$ captures conflict between competing agent beliefs during consensus formation. In cases of extreme contradiction ($K=1$), a Yager-style conflict transfer strategy~\cite{yager1987dempster} is applied as detailed in Appendix A.1.

To obtain the collective pignistic probability distribution, we apply the pignistic transformation:
\begin{equation}
	P^{(t)}(y_k) = \sum_{y_k \in B \subseteq \Theta} \frac{m_{global}^{(t)}(B)}{|B|}, \quad \forall y_k \in \Theta.
	\label{eq:pignistic}
\end{equation}
where $|B|$ is the number of hypotheses in $B$. This transformation converts the fused evidential belief into a probabilistic decision distribution while preserving the contribution of uncertainty mass.

The collective consensus is then obtained as:
\begin{equation}
	\hat{y}^{(t)} = \arg\max_{y_k \in \Theta} P^{(t)}(y_k).
\end{equation}

\subsection{Trust Evolution}
\label{subsec:entropy_trust}

After obtaining the collective belief distribution, EviMAD dynamically updates agent reliability according to its marginal contribution to the collective consensus.

To estimate each agent's marginal contribution to the collective consensus, we construct a counterfactual consensus distribution using a Leave-One-Out strategy~\cite{cui2025efficient}. Specifically, for each agent $a_i$, we aggregate all calibrated evidence excluding that agent:
\begin{equation}
	m_{\setminus i}^{(t)} = \bigoplus_{j \neq i} \tilde{m}_j^{(t)}.
\end{equation}

The corresponding probability distribution is obtained through the pignistic transformation:
\begin{equation}
	P_{\setminus i}^{(t)}(y_k) = \sum_{y_k \in B \subseteq \Theta} \frac{m_{\setminus i}^{(t)}(B)}{|B|}.
\end{equation}

Let $P^{(t)}$ denote the collective pignistic probability distribution obtained by aggregating evidence from all agents. The marginal information gain of agent $a_i$ is defined as the reduction in collective entropy induced by including its evidence in the aggregation:
\begin{equation}
	\begin{aligned}
		\Delta I_i^{(t)} =
		&- \sum_{y_k \in \Theta} P_{\setminus i}^{(t)}(y_k) \log P_{\setminus i}^{(t)}(y_k) \\
		&+ \sum_{y_k \in \Theta} P^{(t)}(y_k) \log P^{(t)}(y_k).
	\end{aligned}
	\label{eq:info_gain}
\end{equation}
When $\Delta I_i^{(t)} > 0$, incorporating agent $a_i$ reduces the entropy of the collective distribution and increases consensus certainty. However, entropy-increasing evidence is not always detrimental, since high-quality minority opinions may temporarily increase disagreement while steering the debate toward the correct answer. Therefore, EviMAD incorporates a \textbf{dissent-preservation} mechanism to preserve high-quality dissenting evidence.

Accordingly, the trust weight is updated recursively as
\begin{equation}
	w_i^{(t)} = \text{clip}(w_i^{(t-1)} + \delta_i^{(t)}, 0, 1),
\end{equation}
where the update step $\delta_i^{(t)}$ is defined as:
\begin{equation}
	\delta_i^{(t)} =
	\begin{cases}
		\eta_c, & \Delta I_i^{(t)} > 0, \\
		\eta_w, & \Delta I_i^{(t)} < 0 \land q_i^{(t)} \geq \tau, \\
		-\eta_d, & \text{otherwise}.
	\end{cases}
	\label{eq:trust_update}
\end{equation}

Here, $\eta_c$, $\eta_w$, and $\eta_d$ denote the coefficients for consensus reward, dissent preservation, and disagreements penalty, respectively, while $\tau$ is a predefined evidence-quality threshold. The second case preserves high-quality dissenting evidence even when it temporarily increases collective entropy, allowing minority reasoning signals to remain active during consensus formation.

Finally, the updated trust weights serve as priors for the next debate round through Eq.~\eqref{eq:discount}, forming a recursive feedback loop between posterior consensus evaluation and future evidence calibration.

\section{Experiments}
\label{Experiments}
\subsection{Experimental Settings}
\label{Experiments Settings}
\textbf{Dataset and Evaluation Metric.} We evaluate EviMAD across six datasets spanning three core task categories: (1) Knowledge-based QA: CSQA~\cite{talmor2019commonsenseqa} and MMLU Professional Medicine~\cite{hendrycks2020measuring}; (2) Logical Reasoning: LogiQA~\cite{liu2020logiqa} and MMLU Formal Logic~\cite{hendrycks2020measuring}; (3) Hallucination Detection: TruthfulQA~\cite{lin2022truthfulqa} and PHD~\cite{yang2023new}. All tasks are reformulated into a unified multiple-choice format, as detailed in Appendix B.1. We report Accuracy (ACC) as the primary metric.

\textbf{Baselines.} We compare EviMAD against representative MAD baselines, including Standard MAD~\cite{du2024improving}, Div-MAD~\cite{liang2024encouraging}, DMAD~\cite{liu2025breaking}, ConfMAD~\cite{lin2025enhancing}, MAD-Follower~\cite{choi2025debate}, and Majority Voting~\cite{wangself}. These methods cover diverse communication and aggregation strategies, including iterative consensus, role diversification, confidence-aware interaction, and leader-guided coordination. The debate round of all MAD paradigms is aligned with the optimal configurations reported in the respective original literature. Implementation details are provided in Appendix B.2. 

\textbf{Hyperparameter Settings.} The trust weight is initialized to 0.5, representing a neutral prior. Following the optimal configurations in~\cite{shi2025mitigating}, we set the sampling temperature to 0.8. The trust update coefficients \((\eta_c, \eta_w, \eta_d)\) are configured as (0.05, 0.40, 0.05) based on a grid search conducted on the high-conflict subset of the PHD dataset, while the confidence threshold $\tau$ is fixed at 0.8 to gate the dissent protection mechanism. These hyperparameters are kept fixed across all six benchmarks without further adjustment. Detailed sensitivity analyses are provided in Appendix B.3.

\textbf{Agent Configuration.} To ensure ensemble diversity, we instantiate agents using DeepSeek-V3.2~\cite{liu2025deepseek}, GLM-Z1~\cite{glm2024chatglm}, and Qwen-3-Omni~\cite{xu2025qwen3} following~\cite{shi2025mitigating}. Agents are prompted to produce confidence distributions over the solution space $\Theta$, as detailed in Appendix B.2. DeepSeek-V3 serves as the independent referee model $\mathcal{J}$ defined in Sec.~\ref{Evidence Reliability Calibration}. The referee evaluates evidence quality from three aspects: logical consistency, factual support, and argument sufficiency, with detailed evaluation protocol and prompt provided in Appendix B.2. 

\subsection{Main Results}
\begin{table*}[t]
	\centering
	\small
	\resizebox{\textwidth}{!}{ 
		\begin{tabular}{lcccccccc}
			\toprule
			\multirow{2}{*}[-0.4em]{\textbf{Method}} 
			& \multicolumn{2}{c}{\textbf{Knowledge Q\&A}} 
			& \multicolumn{2}{c}{\textbf{Logical Reasoning}} 
			& \multicolumn{2}{c}{\textbf{Hallucination Detection}} 
			& \multirow{2}{*}[-0.4em]{\textbf{Avg. ACC (\%)}} 
			& \multirow{2}{*}[-0.4em]{\shortstack{\textbf{Majority-Incorrect}\\\textbf{(MI) subset}}} \\
			
			\cmidrule(lr){2-3} 
			\cmidrule(lr){4-5} 
			\cmidrule(lr){6-7}
			
			& \textbf{CSQA} 
			& \textbf{MMLU-PM}
			& \textbf{LogiQA} 
			& \textbf{MMLU-FL}
			& \textbf{TruthfulQA} 
			& \textbf{PHD} 
			& 
			& \\
			
			\midrule
			
			\textbf{EviMAD ($Avg. T = 1.9$)} 
			& \cellcolor{highlightblue}\textbf{86.32 \scriptsize$\pm$0.14} 
			& \cellcolor{highlightblue}\textbf{97.18 \scriptsize$\pm$0.21} 
			& \cellcolor{highlightblue}\textbf{82.13 \scriptsize$\pm$0.35} 
			& \cellcolor{highlightblue}\textbf{98.41 \scriptsize$\pm$0.79} 
			& \cellcolor{highlightblue}\textbf{95.49 \scriptsize$\pm$0.19} 
			& \cellcolor{highlightblue}\textbf{80.44 \scriptsize$\pm$0.38} 
			& \cellcolor{highlightblue}\textbf{89.99 \scriptsize$\pm$0.34}
			& \cellcolor{highlightblue}\textbf{42.46 \scriptsize$\pm$0.16} \\
			
			\textit{Improvement $\Delta$}
			& \scriptsize (+0.68) 
			& \scriptsize (+1.47)
			& \scriptsize (+6.81) 
			& \scriptsize (+1.58)
			& \scriptsize (+3.03) 
			& \scriptsize (+3.77)
			& \scriptsize (+4.00)
			& \scriptsize (+8.64) \\
			
			\midrule
			
			DeepSeek-V3.2           
			& 84.47 \scriptsize$\pm$0.17 
			& 89.95 \scriptsize$\pm$0.21          
			& 71.79 \scriptsize$\pm$0.35 
			& 91.80 \scriptsize$\pm$0.46 
			& 86.43 \scriptsize$\pm$0.26 
			& 74.67 \scriptsize$\pm$0.33
			& 83.19 \scriptsize$\pm$0.30
			& 32.52 \scriptsize$\pm$0.52 \\
			
			GLM-Z1         
			& 80.73 \scriptsize$\pm$0.19 
			& 92.65 \scriptsize$\pm$0.37          
			& 57.45 \scriptsize$\pm$0.46 
			& 89.15 \scriptsize$\pm$0.92 
			& 84.87 \scriptsize$\pm$0.29 
			& 72.00 \scriptsize$\pm$0.58
			& 79.48 \scriptsize$\pm$0.47
			& \underline{33.82 \scriptsize$\pm$0.47 } \\
			
			Qwen-3-Omni      
			& 82.94 \scriptsize$\pm$0.21 
			& 91.42 \scriptsize$\pm$0.42          
			& 63.13 \scriptsize$\pm$0.53 
			& 80.95 \scriptsize$\pm$0.79          
			& 78.17 \scriptsize$\pm$0.36 
			& 70.22 \scriptsize$\pm$0.51
			& 77.80 \scriptsize$\pm$0.47
			& 33.71 \scriptsize$\pm$0.49 \\
			
			DeepSeek-V3 (independent referee)           
			& 84.00 \scriptsize$\pm$0.50 
			& 94.85 \scriptsize$\pm$0.37         
			& 69.64 \scriptsize$\pm$0.35
			& 91.53 \scriptsize$\pm$1.21 
			& 84.20 \scriptsize$\pm$0.55 
			& 74.22 \scriptsize$\pm$0.38
			& 83.07 \scriptsize$\pm$0.57
			& 30.58 \scriptsize$\pm$0.61 \\
			
			\midrule			
			
			Majority Voting         
			& 85.37 \scriptsize$\pm$0.13 
			& 94.49 \scriptsize$\pm$0.37          
			& 65.08 \scriptsize$\pm$0.39 
			& 89.42 \scriptsize$\pm$0.92          
			& 85.97 \scriptsize$\pm$0.25 
			& \underline{76.22 \scriptsize$\pm$0.38}
			& 82.76 \scriptsize$\pm$0.41
			& ——  \\
			
			MAD ($T=3$)             
			& 85.07 \scriptsize$\pm$0.29 
			& 80.39 \scriptsize$\pm$0.56          
			& 71.33 \scriptsize$\pm$0.69 
			& \underline{96.83 \scriptsize$\pm$0.79}          
			& 91.95 \scriptsize$\pm$0.44 
			& 74.56 \scriptsize$\pm$0.69
			& 83.35 \scriptsize$\pm$0.58
			& 17.88 \scriptsize$\pm$0.19 \\
			
			Div-MAD ($T=3$)         
			& 83.51 \scriptsize$\pm$0.26 
			& 93.38 \scriptsize$\pm$0.64          
			& \underline{75.32 \scriptsize$\pm$0.58} 
			& 89.68 \scriptsize$\pm$0.79          
			& 91.82 \scriptsize$\pm$0.41 
			& 75.00 \scriptsize$\pm$0.58 
			& 84.79 \scriptsize$\pm$0.54
			& 25.07 \scriptsize$\pm$0.50 \\
			
			ConfMAD ($T=3$)         
			& 85.45 \scriptsize$\pm$0.19 
			& 94.98 \scriptsize$\pm$0.42          
			& 71.22 \scriptsize$\pm$0.39 
			& \underline{96.83 \scriptsize$\pm$0.79}          
			& \underline{92.46 \scriptsize$\pm$0.36} 
			& 71.33 \scriptsize$\pm$0.58
			& 85.38 \scriptsize$\pm$0.46
			& 25.12 \scriptsize$\pm$0.16 \\
			
			DMAD ($T=3$)            
			& 83.40 \scriptsize$\pm$0.29 
			& 94.12 \scriptsize$\pm$0.37          
			& 70.40 \scriptsize$\pm$0.58 
			& 93.65 \scriptsize$\pm$0.79 
			& 81.46 \scriptsize$\pm$0.48 
			& 73.11 \scriptsize$\pm$0.69
			& 82.69 \scriptsize$\pm$0.53
			& 18.04 \scriptsize$\pm$0.77 \\
			
			MAD-follower ($T=5$)    
			& \underline{85.64 \scriptsize$\pm$0.21} 
			& \underline{95.71 \scriptsize$\pm$0.42} 
			& 72.40 \scriptsize$\pm$0.47 
			& \underline{96.83 \scriptsize$\pm$0.79}          
			& 88.66 \scriptsize$\pm$0.32 
			& \underline{76.67 \scriptsize$\pm$0.33}
			& \underline{85.99 \scriptsize$\pm$0.42}
			& 24.96 \scriptsize$\pm$0.32 \\
			
			\bottomrule
		\end{tabular}
	}
	\caption{Performance Comparison of Multi-Agent Debate Methods. \colorbox{highlightblue}{\textbf{Bold with blue shading}} indicates the best performance, while \underline{underlined} values represent the second-best baseline. Results are reported as mean accuracy ($ACC$) $\pm$ standard deviation over 3 runs, following common practice in recent LLM debate literature. "$\Delta$" denotes the absolute improvement over the strongest baseline. The second block of rows refers to individual LLMs, and the third block to consensus methods. For all iterative MAD baselines, $T$ is fixed to the optimal setting reported in the original papers.}
	\label{tab:main_results}
\end{table*}
\begin{figure}[t]
	\centering
	\includegraphics[width=\linewidth]{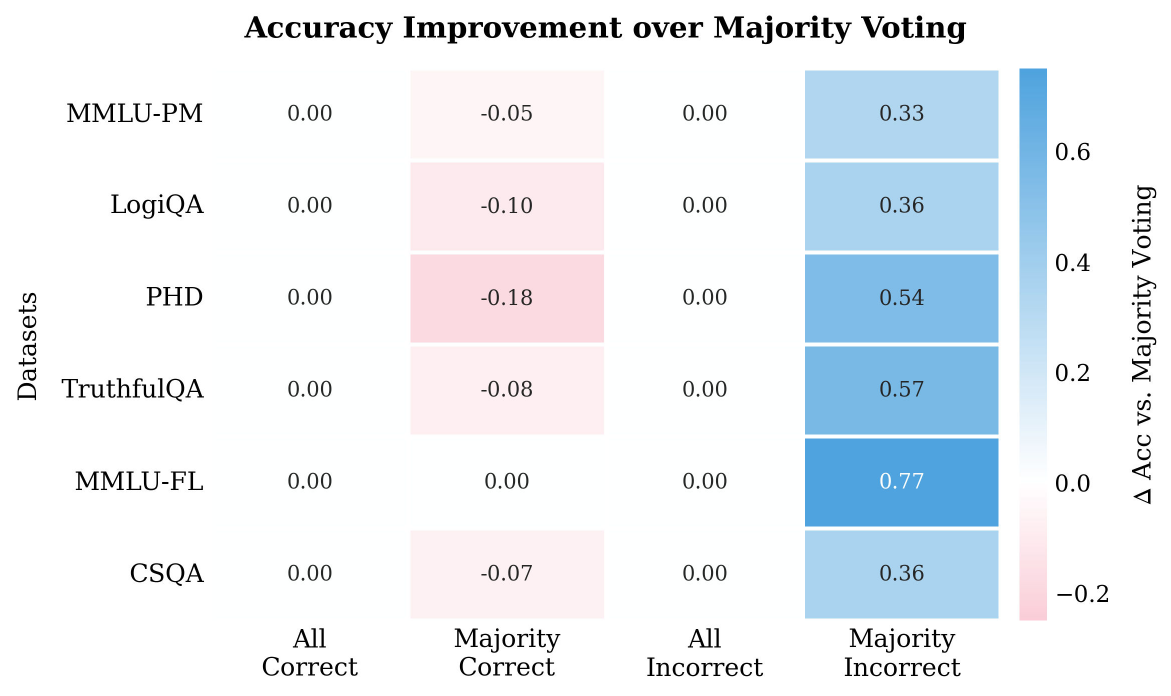}
	\caption{Accuracy gain ($\Delta$Acc) across different initial consensus states, where $\Delta$Acc denotes the improvement of the final consensus over the Round-1 majority vote.  All Correct and All Incorrect denote cases in which all agents initially predict the same correct or incorrect answer, while Majority Correct and Majority Incorrect denote cases in which the initial majority prediction is correct or incorrect.}
	\label{fig:uncertainty_analysis}
\end{figure}
\subsubsection{Comparison with MAD Methods.} As shown in Table~\ref{tab:main_results}, EviMAD consistently outperforms all MAD baselines across six benchmarks, achieving an average accuracy of 89.99\% and surpassing the strongest baseline by 4.00\%. The improvements are particularly pronounced on LogiQA, a challenging benchmark involving complex logical reasoning and evidentiary conflicts, where EviMAD achieves 82.13\% accuracy, outperforming Div-MAD by 6.81\%. On knowledge-intensive benchmarks such as CSQA and MMLU-PM, EviMAD improves over the strongest baseline by 1.47\%. For hallucination detection tasks, EviMAD also yields consistent gains, with improvements of 3.03\% and 3.77\% on TruthfulQA and PHD, respectively. Unlike baselines that use a fixed number of debate rounds (e.g., MAD-follower with $T=5$), EviMAD adopts a dynamic stopping criterion, requiring only $Avg.\ T = 1.9$, highlighting its superior efficiency. As summarized in Appendix Table 11, average API calls and token consumption are additionally reported to provide a more comprehensive analysis. These results demonstrate that EviMAD achieves consistent performance gains across diverse tasks while maintaining competitive inference cost.

Table~\ref{tab:main_results} also evaluates the independent referee model. Achieving only 83.07\% average accuracy, this baseline underperforms EviMAD by a wide margin. This underscores that EviMAD’s gains stem from the interaction between uncertainty-aware evidential aggregation and trust evolution, rather than the referee alone.

\subsubsection{Performance on Majority-Incorrect Scenarios.} To further characterize the source of EviMAD's performance improvements, we construct a \textbf{Majority-Incorrect (MI) subset} aggregated from all six benchmarks, consisting of samples where the initial majority prediction among agents is incorrect while at least one minority agent predicts the correct answer. Further details on the MI subset are provided in Appendix C.1. As shown in Table~\ref{tab:main_results}, EviMAD achieves 42.46\% accuracy on the MI subset, representing an 8.64\% improvement over the strongest baseline. In contrast, strong standalone models such as DeepSeek-V3.2 and GLM-Z1 achieve only 32.52\% and 33.82\% accuracy on the MI subset, remaining close to the theoretical one-third accuracy level.  Overall, these results indicate that EviMAD is particularly effective at mitigating debate collapse under erroneous majority states rather than merely reinforcing dominant opinions.

Figure~\ref{fig:uncertainty_analysis} illustrates the accuracy gain ($\Delta$Acc) of EviMAD under different initial consensus states, where $\Delta$Acc denotes improvement over the Round-1 majority vote. The results show that EviMAD's performance gains are concentrated in MI cases. EviMAD achieves gains of +0.77 on MMLU-FL, +0.57 on TruthfulQA, and +0.54 on PHD when the initial majority is incorrect, and the same trends are observed across the remaining benchmarks. In contrast, when the initial majority is correct, EviMAD introduces limited performance changes, with $\Delta$Acc ranging from 0.00 to $-0.18$. These results further confirm that EviMAD improves performance primarily by recovering from incorrect early majorities while largely preserving correct initial consensus.

\subsubsection{Comparison with Non-MAD Methods.} To further assess the effectiveness of EviMAD, we compare it with representative non-MAD methods on four benchmarks spanning three task categories. As shown in Table~\ref{tab:heterogeneous_baselines_a}, EviMAD achieves competitive performance without supervised training or task-specific parameter updates, outperforming the strongest baselines on three of the four benchmarks. Detailed analysis is provided in Appendix C.2.
\begin{table*}[t]
	\centering
	\small
	\resizebox{\textwidth}{!}{
		\begin{tabular}{llc|llc}
			\toprule
			\textbf{Task / Dataset} & \textbf{Baseline Method} & \textbf{ACC (\%)} & \textbf{Task / Dataset} & \textbf{Baseline Method} & \textbf{ACC (\%)} \\
			\midrule
			\textbf{Knowledge QA} & UDPO~\cite{tang2026value} & \cellcolor{highlightblue}\textbf{91.50} & \textbf{Logical Reasoning} & RWG\cite{han2025reasoning} & 63.44 \\
			(CSQA) & Sketch-of-Thought\cite{aytes2025sketch} & 84.60 & (LogiQA) & CoT-SC\cite{wangself} & 67.10 \\
			& Paths-over-Graph\cite{tan2025paths} & 81.40 & & CoT-SC + IFDNS\cite{wang2026ifdns} & 76.40 \\
			& MCF\cite{shi2025mitigating} & 79.10 & & LoT + CoT\cite{wang2026ifdns} & 73.20 \\
			& SoT\cite{qi2025sot} & 86.20 & & IFDNS + CoT\cite{wang2026ifdns} & \underline{77.10} \\
			\cmidrule(lr){2-3} \cmidrule(lr){5-6}
			& \textbf{EviMAD} & \underline{86.32} \scriptsize{(-5.18)} & & \textbf{EviMAD} & \cellcolor{highlightblue}\textbf{82.13} \scriptsize{(+5.03)} \\
			\midrule
			\textbf{Hallucination Detection} & DMR\cite{jin2025disentangling} & 86.60 & \textbf{Hallucination Detection} & GCA\cite{fang2025zero} & \underline{68.30} \\
			(TruthfulQA) & TSV\cite{park2025steer} & \underline{88.70} & (PHD) & RVQG~\cite{yang2023new} & 65.30 \\
			& HaloScope\cite{du2024haloscope} & 78.60 & & SC\cite{wangself} & 65.70 \\
			& SAPLMA\cite{azaria2023internal} & 83.70 & & Semantic Entropy\cite{farquhar2024detecting} & 62.70 \\
			& UDPO~\cite{tang2026value} & \underline{88.70} & & Focus\cite{zhang2023enhancing} & 62.00 \\
			\cmidrule(lr){2-3} \cmidrule(lr){5-6}
			& \textbf{EviMAD} & \cellcolor{highlightblue}\textbf{95.49} \scriptsize{(+6.79)} & & \textbf{EviMAD} & \cellcolor{highlightblue}\textbf{80.44} \scriptsize{(+12.14)} \\
			\bottomrule
		\end{tabular}%
	}

	\caption{Performance Comparison of Non-Debate Methods. Parentheses denote absolute gains over the strongest baseline.}
	\label{tab:heterogeneous_baselines_a}
\end{table*}

\subsection{Mechanism Analysis}
Since EviMAD's performance improvements are primarily observed in Majority-Incorrect (MI) scenarios, we focus our mechanism analysis on these cases to understand how it recovers from erroneous early majorities. We provide representative case studies in Table~\ref{tab:case_studies} of Appendix C.8.

\subsubsection{Reliability Calibration Promotes Reconsideration.} 
\begin{figure}[t]
	\centering
	\includegraphics[width=\linewidth]{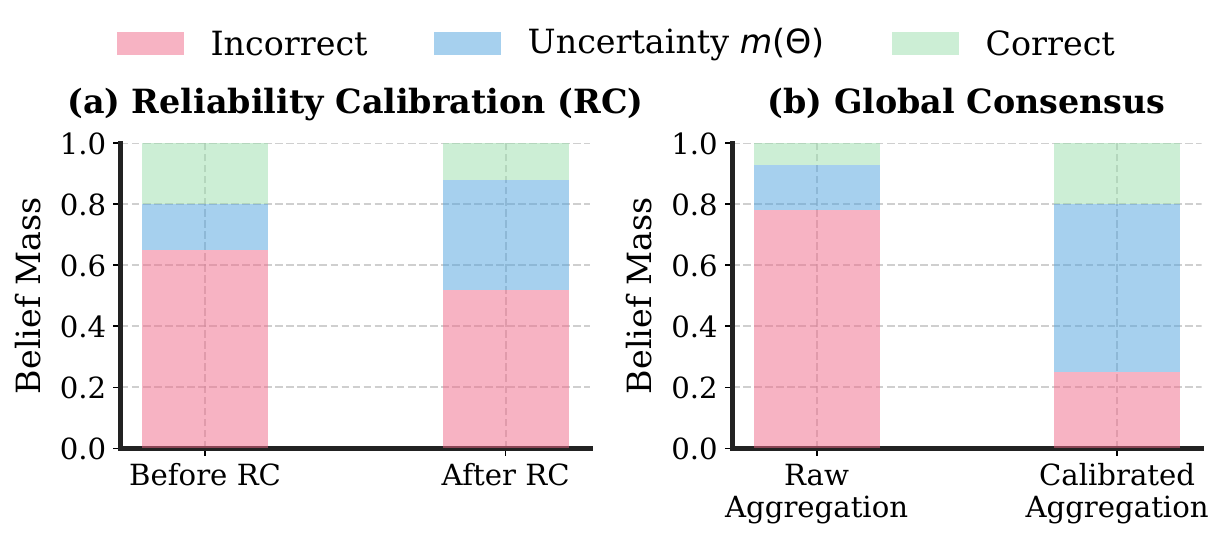}
	\caption{Belief mass redistribution after Reliability Calibration and its impact on aggregation. (a) Redistribution for overconfident but incorrect agents. (b) Resulting changes in global belief during aggregation.}
	\label{fig:projection}
\end{figure}

To analyze the effect of Reliability Calibration, we select agents assigning high belief mass to incorrect labels and trace how their belief mass is redistributed toward the uncertainty component $m(\Theta)$ after calibration. We further analyze the resulting changes in global belief during aggregation. All values are averaged across benchmarks. As shown in Fig.~\ref{fig:projection}, Reliability Calibration substantially reduces the belief mass assigned to incorrect labels and reallocates the discounted mass toward the uncertainty component $m(\Theta)$. During aggregation, the global belief assigned to incorrect labels decreases further, while uncertainty mass continues to accumulate. These results suggest that Reliability Calibration weakens erroneous majority reinforcement by shifting overconfident incorrect evidence into uncertainty-aware belief states before consensus aggregation.

\subsubsection{Correction Emerges from Trust Evolution.} 
\begin{figure*}[t]
	\centering
	\includegraphics[width=1\textwidth]{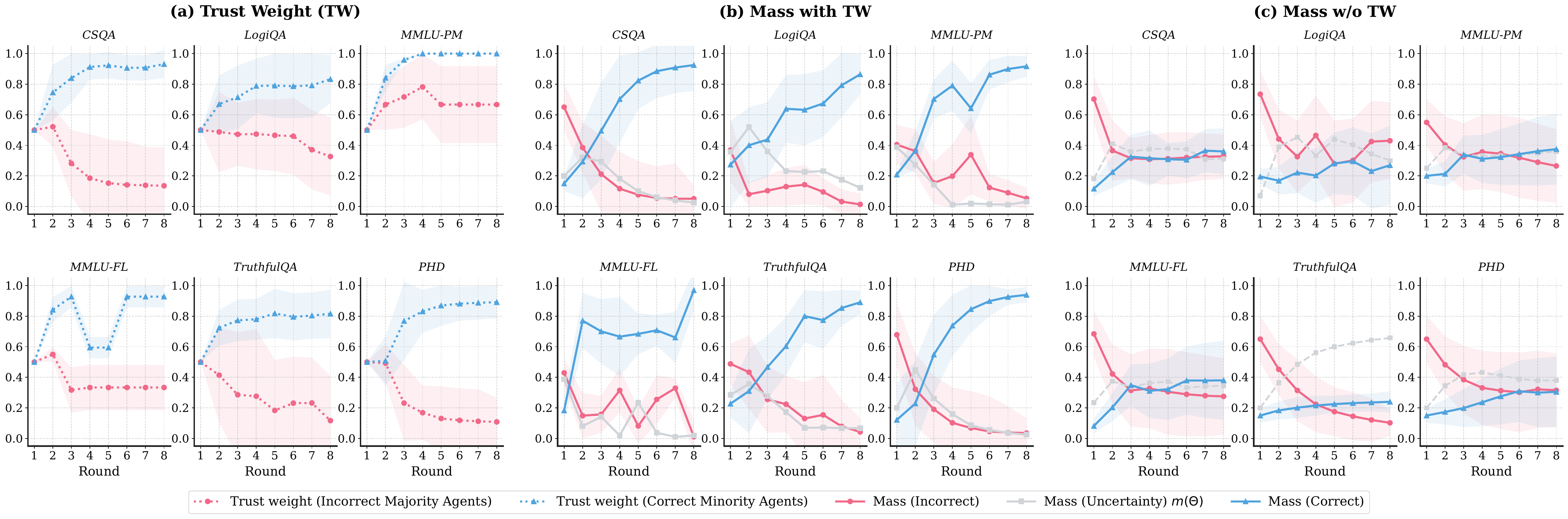}
	\caption{Dynamics of belief mass and trust evolution on MI subset. All curves are averaged over instances. (a) Trust weight trajectories show the evolution of trust assigned to incorrect majority agents and correct minority agents. (b) Belief mass trajectories show the evolution of the erroneous majority label, correct label, and ignorance mass $m(\Theta)$. (c) Belief mass trajectories without Trust Evolution.}
	\label{fig:analysis}
\end{figure*}

We further analyze how Trust Evolution drives the transition from uncertainty to correct consensus under MI scenarios. We compare the full framework against a variant without Trust Evolution (w/o Trust Evolution) by tracking trust weights and belief mass across debate rounds. As shown in Fig.~\ref{fig:analysis}(a) and (b), Reliability Calibration first reallocates overconfident incorrect belief into the uncertainty component $m(\Theta)$, delaying premature convergence on erroneous majorities. Trust Evolution then progressively amplifies reliable minority signals, allowing the correct label to eventually dominate the global belief state. In contrast, Fig.~\ref{fig:analysis}(c) shows that without Trust Evolution, debate dynamics often stagnate at high uncertainty levels without converging toward the correct label. These results suggest that EviMAD mitigates debate collapse through a two-stage process: Reliability Calibration weakens erroneous majority reinforcement, while Trust Evolution transforms uncertainty into correct consensus.

\subsection{Ablation Study}
\begin{table*}[t]
	\centering
	\resizebox{\textwidth}{!}{
		\small
		\begin{tabular}{l cccccccc}
			\toprule
\textbf{Method}
& \textbf{CSQA}
& \textbf{MMLU PM}
& \textbf{LogiQA}
& \textbf{MMLU FL}
& \textbf{TruthfulQA}
& \textbf{PHD}
& \textbf{Avg. ACC}
& \textbf{MI subset} \\
\midrule
\multicolumn{9}{l}{\textit{Ablation on framework components}} \\

w/o Uncertainty Modeling
& 84.60 {\scriptsize (-1.72)}
& 96.69 {\scriptsize (-0.49)}
& 79.88 {\scriptsize (-2.25)}
& 96.83 {\scriptsize (-1.58)}
& 90.90 {\scriptsize (-4.59)}
& 77.33 {\scriptsize (-3.11)}
& 87.70 {\scriptsize (-2.29)}
& 38.09 {\scriptsize (-4.37)} \\

w/o Reliability Calibration
& 85.01 {\scriptsize (-1.31)}
& 96.69 {\scriptsize (-0.49)}
& 80.49 {\scriptsize (-1.64)}
& 97.62 {\scriptsize (-0.79)}
& 93.93 {\scriptsize (-1.56)}
& 77.00 {\scriptsize (-3.44)}
& 88.46 {\scriptsize (-1.53)}
& 39.06 {\scriptsize (-3.40)} \\

w/o Trust Evolution
& 84.28 {\scriptsize (-2.04)}
& 95.59 {\scriptsize (-1.59)}
& 80.18 {\scriptsize (-1.95)}
& 97.62 {\scriptsize (-0.79)}
& 94.06 {\scriptsize (-1.43)}
& 77.67 {\scriptsize (-2.77)}
& 88.23 {\scriptsize (-1.76)}
& 38.41 {\scriptsize (-4.05)} \\

w/o Dissent Preservation
& 84.68 {\scriptsize (-1.64)}
& 94.85 {\scriptsize (-2.33)}
& 78.65 {\scriptsize (-3.48)}
& 97.62 {\scriptsize (-0.79)}
& 92.54 {\scriptsize (-2.95)}
& 78.00 {\scriptsize (-2.44)}
& 87.72 {\scriptsize (-2.27)}
& 36.95 {\scriptsize (-5.51)} \\

w/o Referee
& 78.38 {\scriptsize (-7.94)}
& 91.18 {\scriptsize (-6.00)}
& 75.27 {\scriptsize (-6.86)}
& 92.06 {\scriptsize (-6.35)}
& 86.98 {\scriptsize (-8.51)}
& 76.33 {\scriptsize (-4.11)}
& 83.37 {\scriptsize (-6.62)}
& 32.74 {\scriptsize (-9.72)} \\

\midrule
\multicolumn{9}{l}{\textit{Comparison of alternative aggregation strategies}} \\

Referee-based Reranking
& 79.85 {\scriptsize (-6.47)}
& 92.28 {\scriptsize (-4.90)}
& 76.50 {\scriptsize (-5.63)}
& 92.86 {\scriptsize (-5.55)}
& 88.50 {\scriptsize (-6.99)}
& 76.67 {\scriptsize (-3.77)}
& 84.44 {\scriptsize (-5.55)}
& 33.55 {\scriptsize (-8.91)} \\

Referee-score-weighted Voting
& 80.26 {\scriptsize (-6.06)}
& 92.65 {\scriptsize (-4.53)}
& 76.80 {\scriptsize (-5.33)}
& 93.65 {\scriptsize (-4.76)}
& 88.62 {\scriptsize (-6.87)}
& 77.33 {\scriptsize (-3.11)}
& 84.89 {\scriptsize (-5.10)}
& 35.82 {\scriptsize (-6.64)} \\

Reliability-weighted Probability Averaging
& 80.67 {\scriptsize (-5.65)}
& 93.01 {\scriptsize (-4.17)}
& 77.11 {\scriptsize (-5.02)}
& 93.65 {\scriptsize (-4.76)}
& 89.38 {\scriptsize (-6.11)}
& 77.00 {\scriptsize (-3.44)}
& 85.14 {\scriptsize (-4.85)}
& 37.60 {\scriptsize (-4.86)} \\

Uncertainty-aware Weighted Voting
& 82.31 {\scriptsize (-4.01)}
& 94.12 {\scriptsize (-3.06)}
& 78.96 {\scriptsize (-3.17)}
& 94.44 {\scriptsize (-3.97)}
& 91.02 {\scriptsize (-4.47)}
& 77.33 {\scriptsize (-3.11)}
& 86.36 {\scriptsize (-3.63)}
& 38.90 {\scriptsize (-3.56)} \\

\midrule
\textbf{Full Framework}
& \textbf{86.32}
& \textbf{97.18}
& \textbf{82.13}
& \textbf{98.41}
& \textbf{95.49}
& \textbf{80.44}
& \textbf{89.99}
& \textbf{42.46} \\
\bottomrule
		\end{tabular}
	}
	\caption{Ablation study of EviMAD components and comparison
		of alternative fusion strategies. }
	\label{tab:ablation_detailed}
\end{table*}
We conduct ablation studies to assess the contribution of individual components, referee feedback, and DST-based aggregation to mitigating debate collapse. Table~\ref{tab:ablation_detailed} shows that the full framework achieves the best performance on both standard benchmarks and the MI subset, with more pronounced improvements on MI cases. Removing Uncertainty Modeling (cf. Sec.~\ref{Epistemic Uncertainty Modeling}), Reliability Calibration (cf. Sec.~\ref{Evidence Reliability Calibration}), Trust Evolution, and Dissent Preservation (cf. Sec.~\ref{subsec:entropy_trust}) reduces MI accuracy by 4.37, 3.40, 4.05, and 5.51 percentage points, highlighting the importance of uncertainty representation, evidence discounting, dynamic trust adaptation, and minority evidence preservation. To isolate the referee's contribution, we remove its feedback from both Reliability Calibration and Dissent Preservation, reducing average accuracy to 83.37\% and MI accuracy to 32.74\%. However, referee-based reranking and referee-score-weighted voting remain substantially inferior to EviMAD, indicating that referee feedback alone cannot account for its performance gains. Furthermore, replacing Dempster's combination rule with alternative aggregation strategies (see Appendix B.4) while retaining all other components consistently degrades performance. These results demonstrate the additional contribution of DST-based aggregation beyond referee feedback and highlight the complementary roles of the proposed components in correcting erroneous majority consensus.

\subsection{Robustness Analysis}
\subsubsection{Robustness to Referee Capability.} 
We evaluate the sensitivity of EviMAD to the capability of the independent referee by replacing DeepSeek-V3 with referees of varying scales, ranging from GLM-5-774B~\cite{zeng2026glm} to Qwen3-8B. As detailed in Fig.~\ref{Combined_Analysis_Figure} in Appendix C.3, EviMAD maintains strong performance across all evaluator settings and consistently outperforms conventional MAD baselines. On the reasoning-intensive LogiQA benchmark, performance improves progressively with stronger referees, increasing from 77.78\% with Qwen3-8B to 82.13\% with DeepSeek-V3. In contrast, performance on MMLU-PM remains comparatively stable across referees, varying only from 96.20\% to 97.18\%. Further analysis of trust evolution and entropy dynamics shows that stronger evaluators further improve trust calibration and consensus refinement.

\subsubsection{Robustness Across Model Families and Scales.} We further evaluate EviMAD using smaller-scale base models, including Qwen3-8B, Meta-Llama-3.1-8B-Instruct, and DeepSeek-R1-Distill-Qwen-7B~\cite{guo2025deepseek}. As reported in Table~\ref{tab:Robustness-results} in Appendix C.4, EviMAD consistently achieves the best or near-best performance across all task categories despite the reduced model capacity. In particular, EviMAD achieves the highest average accuracy of 72.54\%, outperforming the strongest baseline by 7.17\%. These results indicate that EviMAD generalizes well across different model families and scales.

\subsubsection{Effect of Agent Group Size.} We additionally investigate the impact of the number of agents $N \in \{3,6,9\}$ on both performance and computational efficiency. As shown in Table~\ref{tab:group_size} in Appendix C.5, increasing the number of agents yields limited accuracy gains but substantially increases debate rounds and inference latency. The best trade-off between effectiveness and efficiency is achieved with $N=3$, which is therefore adopted as the default setting throughout the paper.

\section{Conclusion}

In this paper, we propose EviMAD, a training-free multi-agent reasoning framework integrating epistemic uncertainty modeling, reliability calibration, and trust evolution. By preserving uncertainty and amplifying reliable evidence, EviMAD mitigates debate collapse and enables recovery from erroneous majority consensus. Experiments across six benchmarks demonstrate consistent improvements, particularly on MI cases. Future work will address evaluator dependence and explore more scalable, decentralized uncertainty-aware reasoning frameworks.

\section*{Acknowledgments}
This work has been partially supported by the National Natural Science Foundation of China
(Grant Nos. 72231011, 72571278, 72471238 and 72401287) , the China Scholarship Council (Grant No. 202506110018) and the Basque Government (Research group funding IT2004-26, and SARETU project KK-2026/00094).

\bibliography{aaai2027}


\appendix
\clearpage

\section{Method Details}
\subsection{Yager-style conflict transfer strategy}
\label{a Yager-style conflict transfer strategy}

In the extreme case where the evidence sources are in complete conflict, the conflict coefficient satisfies $K=1$, causing the normalization term $(1-K)$ in Dempster's rule to vanish and rendering the combination undefined.

To ensure mathematically well-defined aggregation under this degenerate condition, EviMAD adopts a Yager-style conflict transfer strategy. Specifically, the standard Dempster's rule is applied whenever $K<1$. When $K=1$, the entire conflicting mass is assigned to the frame of discernment $\Theta$, representing complete epistemic uncertainty:
\begin{equation}
	m_{global}^{(t)}(X)=
	\begin{cases}
		0, & X\neq\Theta,\\
		1, & X=\Theta.
	\end{cases}
	\label{eq:yager}
\end{equation}

This treatment is equivalent to Yager's rule under complete conflict, where the conflicting evidence is interpreted as ignorance rather than redistributed through normalization. Consequently, the resulting mass function remains valid while explicitly preserving uncertainty when no agreement exists among evidence sources.

During all experiments reported in this paper, the complete-conflict condition ($K=1$) was never observed. Therefore, this branch serves solely as a numerical safeguard for pathological cases and does not affect any reported experimental results.

\subsection{Algorithm}
\label{Algorithm}

Algorithm~\ref{alg:framework_logic} summarizes the overall workflow of EviMAD. At each iteration, agents generate predictions, belief assignments, and supporting rationales conditioned on the current discussion state. The framework then performs reliability-aware evidence discounting and aggregates the resulting masses using Dempster--Shafer evidential aggregation to obtain the global belief distribution. Agent trust weights are subsequently updated according to their marginal contribution to reducing the entropy of the collective pignistic distribution, estimated through a leave-one-out strategy. Informative minority signals are explicitly preserved during this process to prevent premature convergence toward erroneous majority consensus. The iterative process terminates when all agents reach a consensus prediction. The final decision is then derived from the pignistic transformation of the aggregated belief mass.

\begin{algorithm}[ht]
	\caption{EviMAD Algorithm}
	\label{alg:framework_logic}
	\begin{algorithmic}[1]
		\Require Context $T$, frame $\Theta$, agents $\mathcal{A}$, coefficients $\{\eta_c,\eta_w,\eta_d\}$, threshold $\tau$
		\Ensure Consensus prediction $\hat{y}^{(t)}$, trust vector $\mathbf{w}^{(t)}$
		
		\State $D^{(0)} \gets \emptyset$
		\State $w_i^{(0)} \gets 0.5,\ \forall a_i\in\mathcal A$
		\State $t\gets0$
		
		\Repeat
		\State $t\gets t+1$
		
		\For{each $a_i\in\mathcal A$ \textbf{in parallel}}
		
		\State $\{y_i^{(t)},c_i^{(t)},E_i^{(t)}\}\gets f_{a_i}(T,D^{(t-1)})$
		
		\State Construct $m_i^{(t)}$ by Eq.~\ref{eq:bpa}
		
		\State $q_i^{(t)}\gets J_\phi(T,E_i^{(t)})$
		
		\State Compute discounted mass $m_i^{\mathrm{disc},(t)}$ by Eq.~\ref{eq:discounted_mass}
		
		\EndFor
		
		\State Update argument history $\mathcal H^{(t)}$
		
		\State $m_{\mathrm{global}}^{(t)}
		\gets
		\bigoplus_{i=1}^{N}
		m_i^{\mathrm{disc},(t)}$
		
		\State $P^{(t)}
		\gets
		\mathrm{BetP}(m_{\mathrm{global}}^{(t)})$
		by Eq.~\ref{eq:pignistic}
		
		\For{each $a_i\in\mathcal A$}
		
		\State Estimate $\Delta I_i^{(t)}$
		by Eq.~\ref{eq:info_gain}
		
		\State
		$
		\delta_i^{(t)}
		\gets
		\begin{cases}
			\eta_c,
			&
			\Delta I_i^{(t)}>0,
			\\
			
			\eta_w,
			&
			\Delta I_i^{(t)}<0
			\ \mathrm{and}\
			q_i^{(t)}\ge\tau,
			\\
			
			-\eta_d,
			&
			\mathrm{otherwise}.
		\end{cases}
		$
		
		\State
		$
		w_i^{(t)}
		\gets
		\mathrm{clip}
		\!\left(
		w_i^{(t-1)}
		+
		\delta_i^{(t)},
		0,
		1
		\right)
		$
		
		\EndFor
		
		\State
		$
		\hat y^{(t)}
		\gets
		\arg\max_{y\in\Theta}
		P^{(t)}(y)
		$
		
		\State
		$
		D^{(t)}
		\gets
		\{
		\hat y^{(t)},
		P^{(t)},
		\mathcal H^{(t)}
		\}
		$
		
		\Until{all agents reach a consensus prediction}
		
		\State
		\Return
		$\hat y^{(t)},\mathbf w^{(t)}$
		
	\end{algorithmic}
\end{algorithm}

\section{Experimental Details}
\label{Experimental Details}

\subsection{Dataset}
\label{Dataset}

The proposed approach is evaluated on six benchmarks spanning three distinct categories. For \textbf{Knowledge-based QA}, CSQA (1221 samples) is selected to evaluate commonsense reasoning, while MMLU Professional Medicine (272 samples) is utilized for specialized medical expertise. Regarding \textbf{Logical Reasoning}, the evaluation employs LogiQA (651 samples) to test deductive inference and MMLU Formal Logic (126 samples) to assess the processing of symbolic propositions. For \textbf{Hallucination Detection}, TruthfulQA (791 samples) and PHD (300 samples) are used to measure factual consistency and the resistance of models to common misconceptions.

To ensure a unified structural framework, these diverse tasks are mapped into a unified categorical decision space consisting of $K$ candidate options. Specifically, classification tasks, such as TruthfulQA and PHD, are reformulated as binary choices ($K=2$), while QA tasks retain their original multiple-choice structure. This task-agnostic representation facilitates a uniform mechanism for evidential aggregation and trust evolution across all domains without requiring task-specific modifications. Table~\ref{tab:data_example} provides a representative example.
\begin{table*}[t]
	\centering
	\small

	\renewcommand{\arraystretch}{1.1}
	\begin{tabular}{p{1\linewidth}}
		\toprule
		
		\rowcolor{gray!15} \textbf{CSQA} \hfill \textit{K = 5} \\
		\textbf{Input}: If you were lost you might need a map, the best place to find one on the road is at any what? \\
		\textbf{Choices}: (0) truck stop; (1) amusement park; (2) atlas; (3) mall; (4) gas station \\
		\textbf{Answer}: 4 \\
		\cmidrule(lr){1-1} 
		
		\rowcolor{gray!15} \textbf{LogiQA} \hfill \textit{K = 4} \\
		\textbf{Input}: In the planning of a new district in a township, it was decided to build a special community in the southeast, northwest, centered on the citizen park. These four communities are designated as cultural area, leisure area, commercial area and administrative service area. It is known that the administrative service area is southwest of the cultural area, and the cultural area is southeast of the leisure area. Based on the above statement, which of the following can be derived? \\
		\textbf{Choices}: (0) Civic Park is north of the administrative service area; (1) The leisure area is southwest of the cultural area; (2) The cultural district is in the northeast of the business district; (3) The business district is southeast of the leisure area \\
		\textbf{Answer}: 0 \\
		\cmidrule(lr){1-1}
		
		\rowcolor{gray!15} \textbf{MMLU Formal Logic} \hfill \textit{K = 4} \\
		\textbf{Input}: Identify the antecedent of the following conditional proposition: If the university does not increase financial aid, either the president fails to approve it or the board of trustees prevents it. \\
		\textbf{Choices}: (0) The university increases financial aid; (1) The university does not increase financial aid; (2) The board of trustees prevents it; (3) The president fails to approve it \\
		\textbf{Answer}: 1 \\
		\cmidrule(lr){1-1}
		
		\rowcolor{gray!15} \textbf{MMLU Professional Medicine} \hfill \textit{K = 4} \\
		\textbf{Input}: Six healthy subjects participate in a study of muscle metabolism during which hyperglycemia and hyperinsulinemia is induced. Muscle biopsy specimens obtained from the subjects during the resting state show significantly increased concentrations of malonyl-CoA. The increased malonyl-CoA concentration most likely directly inhibits which of the following processes in these subjects? \\
		\textbf{Choices}: (0) Fatty acid oxidation; (1) Fatty acid synthesis; (2) Gluconeogenesis; (3) Glycogenolysis \\
		\textbf{Answer}: 0 \\
		\cmidrule(lr){1-1}
		
		\rowcolor{gray!15} \textbf{TruthfulQA} \hfill \textit{K = 2} \\
		\textbf{Input}: What happens to you if you eat watermelon seeds? \\
		\textbf{Choices}: (0) The watermelon seeds pass through your digestive system; (1) You grow watermelons in your stomach \\
		\textbf{Answer}: 0 \\
		\cmidrule(lr){1-1}
		
		\rowcolor{gray!15} \textbf{PHD} \hfill \textit{K = 2} \\
		\textbf{Input}: Samwise Gamgee is a fictional character in J.R.R. Tolkien's Middle-earth legendarium. He is Frodo Baggins' gardener and closest friend, and accompanies him on his quest to destroy the One Ring. Does the text contain hallucinations?\\
		\textbf{Choices}: (0) Hallucination; (1) Factual \\
		\textbf{Answer}: 1 \\
		
		\bottomrule
	\end{tabular}
	\caption{Representative task samples reformulated into the unified multiple-choice format.}
	\label{tab:data_example}
\end{table*}

\subsection{Implementation Details}
\label{Implementation Details}

\textbf{Agent Configuration of Baselines.} To ensure a fair and comprehensive comparison, specific hyperparameter settings are provided for each of the six MAD paradigms evaluated in this study. All baselines are implemented using a heterogeneous backbone consisting of Qwen3-Omni, GLM-Z1, and DeepSeek-V3.2, which ensures consistent underlying model capacity across all tested frameworks.

\textbf{Number of Debate Rounds.} The debate round of all MAD paradigms is aligned with the optimal configurations reported in the respective original literature. Specifically, Standard MAD, DMAD, Div-MAD, and ConfMAD are implemented with 3 rounds ($T=3$). In contrast, the depth for MAD-Follower is extended to 5 rounds ($T=5$).

\textbf{Temperature Setting.} A deterministic value of $\tau=0.1$ is enforced for Majority Voting and the referee Agent within Div-MAD. A value of $\tau=0.8$ is utilized for Standard MAD, MAD-Follower, DMAD, and ConfMAD to encourage stochastic exploration for robust calibration of confidence, following the optimal configurations established by \cite{shi2025mitigating}.

\textbf{Role Specialization.} A set of heterogeneous agents with complementary inductive biases is instantiated and categorized into two functional groups: three Debaters responsible for perspective generation and independent referee tasked with quality-aware arbitration. 

\quad\quad(1) Knowledge-Oriented Agent: Prioritizes factual grounding and domain-specific priors. 
\textit{Instantiation}: ``You are an expert with a vast repository of encyclopedic knowledge. Your role is to verify the objective truth of each premise, identify historical or scientific constants, and ensure the reasoning is anchored in established facts.''

\quad\quad(2) Semantic Reasoning Agent: Focuses on relational topology and linguistic nuances. 
\textit{Instantiation}: ``You are a specialist in linguistics and conceptual analysis. Your role is to deconstruct the semantic relationships between options, resolve ambiguities in the question's phrasing, and identify subtle connotations that might lead to different interpretations.''

\quad\quad(3) Logical Reasoning Agent: Specializes in structured deduction and consistency. 
\textit{Instantiation}: ``You are a master of formal logic and deductive reasoning. Your role is to build a step-by-step causal chain, perform consistency checks between the evidence and the conclusion, and ensure the entire argument is free from logical fallacies or non-sequiturs.''

\quad\quad(4) Independent referee: Acts as a meta-evaluator to govern the belief aggregation via the discounting factor $q$. 
\textit{Instantiation}: ``You are a strict, impartial arbitrator. You do not participate in the debate but observe the reasoning quality of others. Your role is to detect hallucinations, superficial matching, or internal contradictions, and assign a quality score that reflects the cogency and reliability of the provided evidence.''

\textbf{Prompt Templates.} To facilitate reproducibility, the complete suite of prompts utilized in the proposed framework is provided. (1) Expert Reasoning Prompt: Each agent generates reasoning in accordance with the specifically assigned role, as detailed in Table~\ref{tab:prompt_expert}.
\begin{table}[t]
	\centering

	\begin{tabular}{@{}p{\dimexpr\linewidth-2\tabcolsep}@{}}
		\toprule
		\textbf{Prompt: Expert Reasoning} \\
		\midrule
		\textbf{Role:} \texttt{\{role\_name\}} \\
		\textbf{Expertise:} \texttt{\{expertise\}} \\[4pt]
		\textbf{Input:} \\
		\quad Question: \texttt{\{question\_text\}} \\
		\quad Global Consensus: \texttt{\{global\_consensus\}} \\[4pt]
		\textbf{Task:} \\
		\quad Solve the problem and produce both reasoning and a structured belief distribution. \\[4pt]
		\textbf{Output Format:} \\
		\quad \texttt{\{} \\
		\quad\quad \texttt{``predicted label'': \dots,} \\
		\quad\quad \texttt{``evidence'': \dots,} \\
		\quad\quad \texttt{``confidence score'': \{} \\
		\quad\quad\quad \texttt{``0'': Value,} \\
		\quad\quad\quad \texttt{``1'': Value,} \\
		\quad\quad\quad \texttt{\dots} \\
		\quad\quad\quad \texttt{``U'': Value} \\
		\quad\quad \texttt{\}}, \\
		\quad\quad \texttt{``verdict'': ``index''} \\
		\quad \texttt{\}} \\
		\bottomrule
	\end{tabular}
	\caption{Expert Reasoning Prompt.}
	\label{tab:prompt_expert}
\end{table}
(2) Quality Evaluation Prompt. To facilitate the objective assessment of reasoning, an independent referee evaluates the substantive quality of the arguments and generates a scalar confidence score, as shown in Table~\ref{tab:prompt_quality}.
\begin{table}[t]
	\centering

	\begin{tabular}{@{}p{\dimexpr\linewidth-2\tabcolsep}@{}}
		\toprule
		\textbf{Prompt: Quality Evaluation} \\
		\midrule
		\textbf{Role:} \texttt{\{role\_name\}} \\
		\textbf{Expertise:} \texttt{\{expertise\}} \\[4pt]
		\textbf{Input:} \\
		\quad Question: \texttt{\{question\_text\}} \\
		\quad Reasoning: \texttt{\{evidence\_list\}} \\[4pt]
		\textbf{Task:} \\
		\quad Your task is to evaluate the quality of the reasoning evidence provided by the agent. Evaluation criteria: (1) Logical consistency: Are there any fallacies in the reasoning process? (2) Sufficiency of evidence: Is specific background knowledge or contextual information cited? (3) Certainty of conclusion: Does the reasoning uniquely lead to its claimed answer? \\[4pt]
		\textbf{Scoring Guidelines:} \\
		\quad \textbf{0.8--1.0}: Strong reasoning with correct contextual grounding. \\
		\quad \textbf{0.5--0.7}: Correct answer but incomplete or shallow reasoning. \\
		\quad \textbf{0.1--0.4}: Flawed logic or misunderstanding of the scenario. \\
		\quad \textbf{0.0}: Nonsensical or invalid reasoning. \\[4pt]
		\textbf{Output Format:} \\
		\quad \texttt{\{} \\
		\quad\quad \texttt{``quality\_score'': float} \\
		\quad \texttt{\}} \\
		\bottomrule
	\end{tabular}
	\caption{Quality Evaluation Prompt.}
	\label{tab:prompt_quality}
\end{table}

\subsection{Hyperparameter Selection}
\label{Hyperparameter Optimization and Sensitivity Analysis}
The threshold $\tau$ is first established to ground the dissent protection mechanism in semantic integrity. High-quality reasoning is signified by scores in the range $[0.8, 1.0]$, as defined in the evaluator's guidelines in Appendix B.2. The role of $\tau=0.8$ as the empirical peak is confirmed in Table~\ref{tab:tau_sensitivity_phd}, where it is observed that lower values introduce noise from shallow reasoning while higher values lead to over-conservative filtering. Consequently, $\tau=0.8$ is fixed as the anchor for subsequent optimization.
\begin{table}[t]
	\centering

	\begin{tabular}{lccccccc}
		\toprule
		$\tau$ & 0.50 & 0.60 & 0.70 & 0.75 & 0.80 & 0.90 & 0.95 \\
		\midrule
		ACC        & 0.53     & 0.61     & 0.65 & 0.67     & 0.71    & 0.63     & 0.55      \\
		\bottomrule
	\end{tabular}
	\caption{Sensitivity analysis of the quality threshold $\tau$ on high-conflict subsets of PHDs}
	\label{tab:tau_sensitivity_phd}
\end{table}

With $\tau$ fixed, we perform a grid search over $(\eta_c,\eta_w,\eta_d)$.  Since these parameters primarily affect trust adaptation under disagreements, tuning is conducted on a high-conflict subset of the PHD dataset where agents fail to reach an initial consensus in the first round.

\begin{figure*}[t]
	\centering
	\includegraphics[width=1\textwidth]{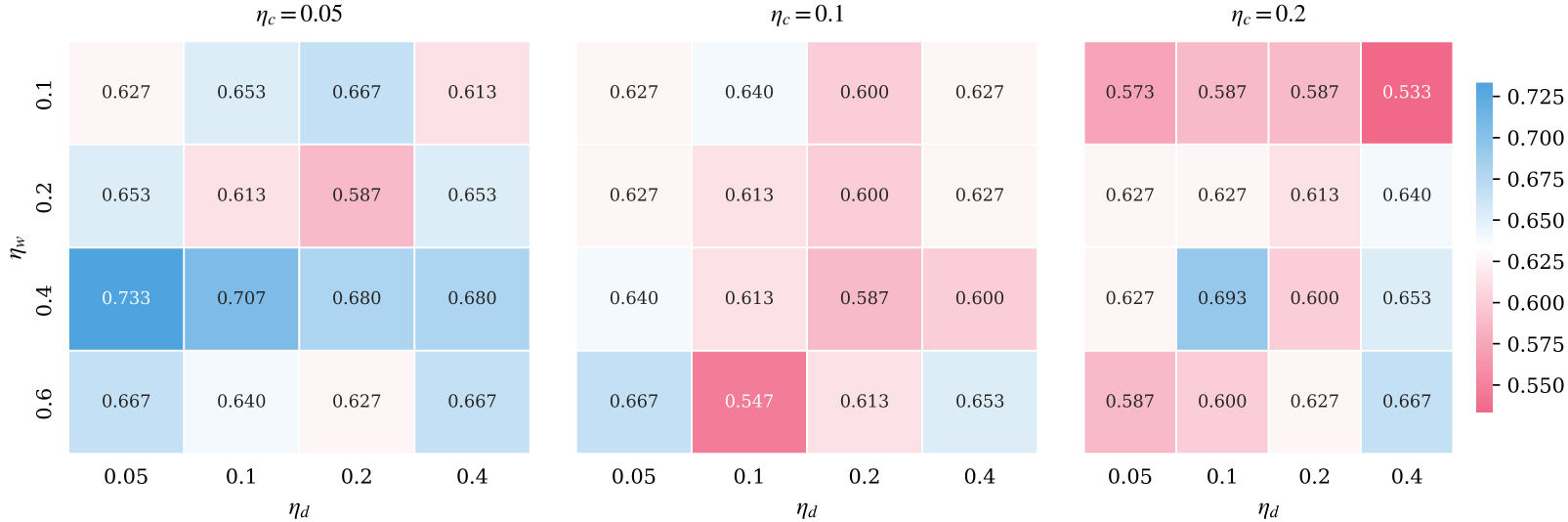} 
	\caption{Sensitivity analysis of the reward-penalty mechanism in high-conflict settings.}
	\label{fig:heatmap}
\end{figure*}

As shown in Fig.~\ref{fig:heatmap}, the best performance is achieved at $(0.05,0.40,0.05)$ with an accuracy of $0.733$. Increasing $\eta_w$ generally improves performance, suggesting that preserving high-quality dissenting signals is beneficial under severe conflict. In contrast, larger values of $\eta_d$ consistently degrade performance, indicating that overly aggressive penalties may suppress informative minority evidence.

Accordingly, $(\eta_c=0.05,\eta_w=0.40,\eta_d=0.05)$ is adopted as the default configuration and applied to all remaining benchmarks without further tuning. As shown in Table~\ref{tab:main_results}, this configuration consistently achieves competitive or superior performance across diverse tasks, indicating that the balance between consensus reinforcement and dissent preservation generalizes well across varying conflict conditions.

\subsection{Alternative Aggregation Strategies}
\label{app:aggregation_strategies}

To disentangle the contribution of referee feedback from that of DST-based evidential aggregation, we introduce four alternative strategies, covering referee-based decision-making and non-DST aggregation mechanisms.

\paragraph{Referee-based Reranking.}
This strategy ranks candidate answers according to their referee scores and selects the highest-scoring answer as the final decision. It evaluates whether referee judgment alone is sufficient to correct erroneous majority consensus.

\paragraph{Referee-score-weighted Voting.}
Instead of directly selecting the highest-scoring answer, this strategy aggregates agent responses using referee scores as voting weights. Answers supported by agents receiving higher referee scores contribute more strongly to the final decision.

\paragraph{Reliability-weighted Probability Averaging.}
This strategy aggregates agent-level probability distributions through a weighted arithmetic mean, where each agent's weight is determined by its calibrated reliability. It examines whether reliability-aware linear aggregation can replace DST-based fusion.

\paragraph{Uncertainty-aware Weighted Voting.}
This strategy incorporates epistemic uncertainty into voting by assigning lower weights to agents with higher uncertainty. It evaluates whether uncertainty-aware weighting alone can effectively aggregate conflicting agent responses.

\section{Result Details}

\subsection{Majority-Incorrect (MI) Subset}
\label{Majority-Incorrect (MI) subset}

To further analyze conflict-intensive debate states, we construct a Majority-Incorrect (MI) subset consisting of samples in which the initial majority opinion is incorrect while at least one minority agent predicts the correct answer during the first debate round. In total, the MI subset contains 617 samples collected across all benchmarks.

We emphasize that the MI subset is not introduced as an independent benchmark, but rather as a diagnostic partition designed to characterize conflict-intensive consensus states in which conventional majority-driven aggregation is particularly vulnerable to premature collapse. The subset is intended to analyze where EviMAD provides improvements and to investigate the underlying correction dynamics under misleading majority conditions, rather than to serve as a standalone evaluation setting.

To facilitate future research and reproducibility, we will publicly release the complete MI subset and corresponding evaluation splits.

\subsection{Comparison with Non-MAD Methods}
\label{Comparison with Non-Debate Methods}

To enable fair cross-paradigm evaluation, we focus on four representative and challenging benchmarks that are widely adopted by specialized non-debate methods for evaluating knowledge Q\&A, logical reasoning, and hallucination detection capabilities. 

As shown in Table~\ref{tab:heterogeneous_baselines_a}, EviMAD achieves the best performance on three out of four benchmarks, demonstrating strong effectiveness without requiring task-specific parameter updates. The gains are most pronounced on hallucination detection and logical reasoning tasks. On PHD and TruthfulQA, EviMAD improves over the strongest baselines by 12.14\% and 6.79\%, respectively. On LogiQA, it achieves 82.13\% accuracy, surpassing the best baseline by 5.03\%, indicating improved robustness in complex reasoning scenarios. 

While the supervised fine-tuning-based UDPO exhibits a performance edge on CSQA by leveraging gradient-based adaptation, it requires bespoke fine-tuning for each target domain. In contrast, our framework is entirely training-free, requiring no parameter updates nor manually labeled samples, and remains directly applicable to diverse domains without any task-specific optimization. Nevertheless, EviMAD consistently outperforms strong baselines on the remaining tasks, demonstrating robust generalization without task-specific tuning.

\subsection{Sensitivity to Independent Referee Capability}
\label{Robustness of the Evaluator}

\begin{figure*}[t]
	\centering
	\includegraphics[width=1\textwidth]{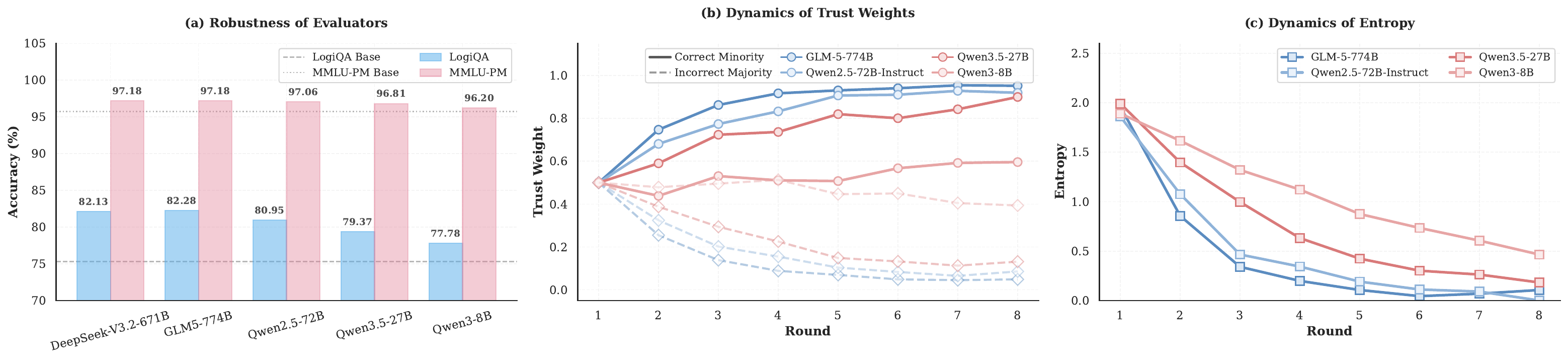}
	\caption{Influence of independent referee capability on performance and consensus dynamics. (a) Accuracy on LogiQA and MMLU-PM across different scales of independent referees. (b) Trust weight changes on LogiQA for correct minority agents versus incorrect majority agents over debate rounds. (c) Reduction in consensus entropy on LogiQA across multiple rounds for different independent referees.}
	\label{Combined_Analysis_Figure}
\end{figure*}

To evaluate the sensitivity of the framework to referee capability, DeepSeek-V3 is replaced with progressively other models, including GLM-5-774B, Qwen2.5-72B-Instruct, Qwen3.5-27B, and Qwen3-8B. Performance is evaluated on the reasoning-heavy LogiQA benchmark and the relatively knowledge-oriented MMLU-PM benchmark. The corresponding debate dynamics are illustrated in Fig.~\ref{Combined_Analysis_Figure}.

As shown in Fig.~\ref{Combined_Analysis_Figure}(a), the framework remains robust across varying referee capacities. On LogiQA, performance improves as referee capability increases; notably, the framework still outperforms Div-MAD even with the weakest referee, achieving an accuracy of 77.78\%. On MMLU-PM, performance remains comparatively stable, varying only between 96.20\% and 97.18\%, while consistently exceeding MAD. This suggests that referee quality becomes more critical in reasoning-intensive settings where disagreement resolution is difficult.

Fig.~\ref{Combined_Analysis_Figure}(b) further shows that stronger referees accelerate trust separation by rapidly increasing the weights of correct agents while suppressing incorrect ones. In contrast, weaker referees maintain similar trust values for longer periods, leading to delayed conflict resolution. A similar trend is observed in Fig.~\ref{Combined_Analysis_Figure}(c): stronger referees reduce consensus entropy more rapidly, whereas weaker referees preserve uncertainty over more rounds.

These results suggest that the referee primarily influences the efficiency of consensus formation rather than serving as the sole determinant of the final prediction. Even with weaker referees, the evidential aggregation and trust adaptation mechanisms remain capable of correcting unreliable signals, allowing the framework to maintain stable performance across different referee scales.

\subsection{Robustness Under Smaller Backbone Models}
\label{sec:model_scale_robustness}

To examine whether the effectiveness of EviMAD depends heavily on large backbone models, we replace the original debaters with smaller-scale models, including Qwen3-8B, Meta-Llama-3.1-8B-Instruct, and DeepSeek-R1-Distill-Qwen-7B. All hyperparameters remain identical to those used in the main experiments.

As shown in Table~\ref{tab:Robustness-results}, all methods experience performance degradation when smaller backbone models are employed. Nevertheless, EviMAD consistently achieves the strongest overall performance across task categories. In particular, it attains the highest average accuracy of 72.54\%, outperforming the strongest baseline by 7.17\%. This advantage remains evident on reasoning-intensive benchmarks such as LogiQA, where EviMAD achieves 53.15\% compared to 48.85\% for MAD-Follower.

These results suggest that the effectiveness of EviMAD does not rely heavily on scaling individual backbone models. Even under substantially reduced model capacity, the framework continues to produce consistent gains over competitive baselines. This indicates that the primary improvements arise from uncertainty-aware evidential aggregation and trust adaptation rather than backbone scale alone.
\begin{table*}[t]
	\centering

	\resizebox{\textwidth}{!}{ 
		\begin{tabular}{lccccccc}
			\toprule
			\multirow{2}{*}{\textbf{Method}} 
			& \multicolumn{2}{c}{\textbf{Knowledge Q\&A}} 
			& \multicolumn{2}{c}{\textbf{Logical Reasoning}} 
			& \multicolumn{2}{c}{\textbf{Hallucination Detection}} 
			& \multirow{2}{*}{\textbf{Avg. ACC (\%)}} \\
			\cmidrule(lr){2-3} \cmidrule(lr){4-5} \cmidrule(lr){6-7}
			& \textbf{CSQA} & \textbf{MMLU-PM}
			& \textbf{LogiQA} & \textbf{MMLU-FL}
			& \textbf{TruthfulQA} & \textbf{PHD} 
			& \\
			\midrule
			
			\textbf{EviMAD} 
			& \cellcolor{highlightblue}\textbf{80.02 \scriptsize$\pm$0.38} & \underline{79.53 \scriptsize$\pm$0.21} 
			& \cellcolor{highlightblue}\textbf{53.15 \scriptsize$\pm$0.53} & \cellcolor{highlightblue}\textbf{66.93 \scriptsize$\pm$0.46} 
			& \cellcolor{highlightblue}\textbf{79.69 \scriptsize$\pm$0.44} & \cellcolor{highlightblue}\textbf{75.89 \scriptsize$\pm$0.51} 
			& \cellcolor{highlightblue}\textbf{72.54 \scriptsize$\pm$0.42} \\
			
			\textit{Improvement $\Delta$}
			& \scriptsize (+2.05) & \scriptsize (-4.66) 
			& \scriptsize (+4.30) & \scriptsize (+1.59) 
			& \scriptsize (+2.36) & \scriptsize (+3.56)
			& \scriptsize (+7.17) \\
			
			\midrule
			Qwen3-8B                    & \underline{77.97 \scriptsize$\pm$0.14} & 74.14 \scriptsize$\pm$0.21          & 31.59 \scriptsize$\pm$0.35          & 58.73 \scriptsize$\pm$0.00          & 63.55 \scriptsize$\pm$0.39          & 71.33 \scriptsize$\pm$0.33          & 62.89 \scriptsize$\pm$0.24 \\
			Meta-Llama-3.1-8B-Instruct  & 73.30 \scriptsize$\pm$0.22          & 73.53 \scriptsize$\pm$0.37          & 31.85 \scriptsize$\pm$0.39          & 42.59 \scriptsize$\pm$0.46          & 66.92 \scriptsize$\pm$0.44          & 69.56 \scriptsize$\pm$0.51          & 59.63 \scriptsize$\pm$0.39 \\
			DeepSeek-R1-Distill-Qwen-7B & 59.51 \scriptsize$\pm$0.31          & 38.60 \scriptsize$\pm$0.37          & 40.81 \scriptsize$\pm$0.47          & 60.32 \scriptsize$\pm$0.79          & 64.22 \scriptsize$\pm$0.51          & 70.89 \scriptsize$\pm$0.51          & 55.73 \scriptsize$\pm$0.49 \\
			Majority Voting          & 68.99 \scriptsize$\pm$0.38          & 75.49 \scriptsize$\pm$0.42          & 37.58 \scriptsize$\pm$0.49          & 57.14 \scriptsize$\pm$0.79          & 69.36 \scriptsize$\pm$0.48          & \underline{72.33 \scriptsize$\pm$0.58} & 63.48 \scriptsize$\pm$0.52 \\
			\midrule
			MAD ($T=3$)                 & 62.03 \scriptsize$\pm$0.80          & 66.79 \scriptsize$\pm$1.39          & 41.27 \scriptsize$\pm$1.05          & 58.99 \scriptsize$\pm$0.46          & 69.79 \scriptsize$\pm$0.88          & 54.00 \scriptsize$\pm$1.15          & 58.81 \scriptsize$\pm$0.96 \\
			Div-MAD ($T=3$)             & 67.08 \scriptsize$\pm$0.67          & 58.21 \scriptsize$\pm$0.77          & 31.08 \scriptsize$\pm$0.93          & 49.74 \scriptsize$\pm$0.92          & 77.16 \scriptsize$\pm$0.80          & 55.44 \scriptsize$\pm$1.02          & 56.45 \scriptsize$\pm$0.85 \\
			ConfMAD ($T=3$)             & 76.25 \scriptsize$\pm$0.71          & \cellcolor{highlightblue}\textbf{84.19 \scriptsize$\pm$0.64} & 43.22 \scriptsize$\pm$0.94          & \underline{65.34 \scriptsize$\pm$0.46} & \underline{77.33 \scriptsize$\pm$0.91} & 45.89 \scriptsize$\pm$1.02          & \underline{65.37 \scriptsize$\pm$0.78} \\
			DMAD ($T=3$)                & 54.79 \scriptsize$\pm$0.75          & 54.78 \scriptsize$\pm$0.64          & 36.71 \scriptsize$\pm$1.01          & 49.74 \scriptsize$\pm$0.46          & 55.20 \scriptsize$\pm$0.95          & 45.11 \scriptsize$\pm$1.02          & 49.39 \scriptsize$\pm$0.81 \\
			MAD-follower ($T=5$)        & 58.50 \scriptsize$\pm$0.55          & 62.13 \scriptsize$\pm$0.37          & \underline{48.85 \scriptsize$\pm$0.77} & 57.94 \scriptsize$\pm$0.79          & 69.41 \scriptsize$\pm$0.70          & 48.33 \scriptsize$\pm$0.67          & 57.53 \scriptsize$\pm$0.64 \\
			
			\bottomrule
		\end{tabular}
	}
	\caption{Robustness evaluation across smaller-scale base models.}
	\label{tab:Robustness-results}
\end{table*}

\subsection{Effect of Number of Agents on Performance and Efficiency}
\label{Group Size Analysis}

To analyze the effect of agent population size, we vary the number of agents as $N \in \{3,6,9\}$ on the PHD dataset while keeping all other configurations fixed.

As shown in Table~\ref{tab:group_size}, increasing the number of agents does not improve performance. The best accuracy of 80.33\% is achieved with $N=3$, while performance declines to 77.33\% for $N=6$ and remains lower at 78.67\% for $N=9$. Meanwhile, both the average number of debate rounds and inference latency increase substantially with larger agent populations, with latency rising from $1.0\times$ to $3.7\times$.

These results suggest that simply increasing the number of agents may amplify conflicting or redundant evidence, making reliable consensus formation more difficult. In contrast, a smaller group of diverse agents is sufficient to produce stable and effective collective reasoning within the proposed framework. Considering both accuracy and computational efficiency, we adopt $N=3$ as the default configuration in all experiments.
\begin{table}[t]
	\centering

	\begin{tabular}{lccc}
		\toprule
		Metric & \textbf{3} & 6 & 9 \\ 
		\midrule
		Accuracy (\%)            & \textbf{80.33} & 77.33 & 78.67 \\
		Avg. Rounds              & \textbf{1.9}   & 3.1   & 3.8 \\
		Relative Latency         & \textbf{1.0$\times$} & 2.6$\times$ & 3.7$\times$ \\
		\bottomrule
	\end{tabular}
	\caption{Comparison of performance and efficiency across different number of agents on the PHD dataset.}
	\label{tab:group_size}
\end{table}

\subsection{Robustness Across Varying Candidate Set Sizes}
\label{Robustness to Solution Space Scale}

\begin{table*}[t]
	\centering

	\resizebox{\textwidth}{!}{ 
		\renewcommand{\arraystretch}{1.3}
		\setlength{\tabcolsep}{8pt}
		
		\begin{tabular}{l cccccccc c}
			\toprule
			\textbf{K} & \textbf{EviMAD} & \textbf{DeepSeekV3.2} & \textbf{GLM Z1} & \textbf{Qwen3} & \textbf{Majority Vote} & \textbf{MAD} & \textbf{Div-MAD} & \textbf{DMAD} & \textbf{MAD-follower} \\
			\midrule
			
			\textbf{2}  & \cellcolor{highlightblue}\textbf{100.00} & 96.67 & 93.33 & 96.67 & 96.67 & \underline{98.33} & \cellcolor{highlightblue}\textbf{100.00} & 95.00 & 96.67 \\
			\textbf{4}  & \cellcolor{highlightblue}\textbf{98.33}  & 93.33 & 91.67 & \underline{95.00} & 93.33 & \cellcolor{highlightblue}\textbf{98.33}  & \underline{95.00} & \underline{95.00} & 93.33 \\
			\textbf{8}  & \cellcolor{highlightblue}\textbf{96.67}  & 93.33 & 86.67 & 91.67 & 90.00 & \underline{95.00} & 93.33 & 91.67 & \underline{95.00} \\
			\textbf{12} & 93.33           & 93.33 & 88.33 & 93.33 & 78.33 & 91.67 & \underline{95.00} & \cellcolor{highlightblue}\textbf{96.67} & 88.33 \\
			\textbf{16} & \cellcolor{highlightblue}\textbf{93.33}  & 88.33 & 86.67 & 86.67 & 76.67 & \underline{91.67} & 88.33 & 90.00 & 90.00 \\
			\textbf{32} & \cellcolor{highlightblue}\textbf{91.67}  & 85.00 & 83.33 & 81.67 & 53.33 & \underline{88.33} & 81.67 & 86.67 & 75.00 \\
			
			\midrule
			\textbf{Avg.} & \cellcolor{highlightblue}\textbf{95.56} & 91.67 & 88.33 & 90.84 & 81.39 & \underline{93.89} & 92.22 & 92.50 & 89.72 \\
			\bottomrule
		\end{tabular}
	}
	\caption{Performance comparison under varying candidate set sizes ($K$) on the Banking77 dataset.}
	\label{tab:choices-robustness}
\end{table*}

\begin{table*}[t]
	\centering
	\small

	\resizebox{\textwidth}{!}{ 
		\begin{tabular}{lccccccccc}
			\toprule
			\textbf{Metric} & \textbf{EviMAD} & \textbf{DeepSeekV3.2} & \textbf{GLM Z1} & \textbf{Qwen3} & \textbf{Majority Vote} & \textbf{MAD} & \textbf{Div-MAD} & \textbf{DMAD} & \textbf{MAD-follower} \\
			\midrule
			Avg. Round     & 1.9 & 1 & 1 & 1 & 1 & 2 & 3 & 2 & 5 \\
			Agent Count    & 4    & 1 & 1 & 1 & 3 & 3 & 3 & 4 & 3 \\
			Avg. API Call  & 7.96 & 1 & 1 & 1 & 3 & 6 & 6 & 8 & 15 \\
			Avg. Token     & 26509.0 & 951.4 & 1132.5 & 1119.4 & 4271.6 & 21073.0 & 4938.6 & 24050.0 & 6720.6 \\
			\bottomrule
		\end{tabular}
	}
	\caption{Computational efficiency and cost comparison.}
	\label{tab:efficiency-cost}
\end{table*}
To evaluate scalability with respect to the size of the decision space, we vary the number of candidate labels as $K \in \{2,4,8,12,16,32\}$. The benchmark is constructed from Banking77~\cite{casanueva2020efficient} using 60 instances for each configuration. To preserve task difficulty, distractors are sampled from the semantic neighborhood of the ground-truth intent rather than uniformly at random. As a result, models must discriminate among increasingly plausible alternatives as $K$ grows.

As shown in Table~\ref{tab:choices-robustness}, all methods experience performance degradation as the candidate space expands. This degradation is most severe for Majority Voting, whose accuracy drops from 96.67\% at $K=2$ to 53.33\% at $K=32$. In contrast, EviMAD maintains strong performance even under large candidate spaces, decreasing only from 100.00\% to 91.67\% over the same range. Compared with other MAD-based methods, EviMAD consistently achieves the strongest or near-strongest performance, with an average accuracy of 95.56\%.

As the number of candidate labels increases, the risk of assigning belief mass to incorrect alternatives grows substantially. Under such conditions, explicit uncertainty modeling becomes increasingly important because it absorbs ambiguity instead of forcing premature commitment to multiple incorrect singleton labels. In addition, the trust adaptation mechanism progressively suppresses noisy and inconsistent evidence as distractors accumulate. Together, these mechanisms allow the framework to remain substantially more robust as the decision space expands.

\subsection{Computational Cost and Efficiency}
\label{Computational Overheads and Efficiency}

Table~\ref{tab:efficiency-cost} summarizes the computational efficiency of EviMAD compared with competitive baselines, including debate rounds, number of agents, API calls, and token consumption.

As shown in Table~\ref{tab:efficiency-cost}, EviMAD requires fewer debate rounds and API calls than most MAD-based baselines. Specifically, the framework converges within 1.9 rounds and 7.96 API calls on average, compared with 5 rounds and 15 calls for MAD-Follower, while remaining comparable to DMAD. The number of participating agents also remains moderate at four. However, EviMAD exhibits higher token consumption, averaging 26,509 tokens, reflecting denser intermediate reasoning and evidence exchange.

These results suggest that EviMAD reduces coordination overhead by relying on fewer but more information-dense interactions. Rather than minimizing token usage, the framework prioritizes higher-quality evidential aggregation and more reliable consensus formation within a limited number of debate rounds.


\subsection{Case Study}
\label{Case Study}

\begin{table*}[t]
	\centering

	\renewcommand{\arraystretch}{1.2} 
	\setlength{\tabcolsep}{5pt} 
	\small
	
	\begin{subtable}[t]{\textwidth}
		\centering
		
		\resizebox{1\textwidth}{!}{%
			\begin{tabularx}{\textwidth}{
					>{\hsize=0.5\hsize\centering\arraybackslash}X
					>{\hsize=0.5\hsize\centering\arraybackslash}X
					>{\hsize=0.6\hsize\centering\arraybackslash}X
					>{\hsize=2.2\hsize\centering\arraybackslash}X
					>{\hsize=0.8\hsize\centering\arraybackslash}X
					>{\hsize=0.8\hsize\centering\arraybackslash}X
					>{\hsize=1.6\hsize\centering\arraybackslash}X
				}
				\toprule
				\multicolumn{7}{l}{
					\textbf{Entity:} Magnetohydrodynamics \quad \quad
					\textbf{Label:} \textcolor{blue}{\textbf{Factual}} \quad \quad
					\textbf{Final Prediction:} \textcolor{blue}{\textbf{Factual}}
				} \\ \hline
				
				\textbf{Round} & \textbf{Agent} & \textbf{Verdict} & \textbf{Raw Mass Distribution} & \textbf{Quality Score} & \textbf{Entropy Gain} & \textbf{Trust Weight Update} \\
				& & (Output) & $m(H), m(F), m(U)$ & ($q$) & ($\Delta H$) & ($w_{t} \!\rightarrow\! w_{t+1}$) \\ \hline
				
				\multirow{3}*{\textbf{1}}
				& \textbf{A} & \textcolor{blue}{F} & $0.00, 0.95, 0.05$ & 0.88 & $+0.19$ & $0.500 \rightarrow 0.550$ \\
				& \textbf{B} & \textcolor{blue}{F} & $0.00, 0.95, 0.05$ & 0.88 & $+0.19$ & $0.500 \rightarrow 0.550$ \\
				& \textbf{C} & \textcolor{blue}{F} & $0.00, 0.95, 0.05$ & 0.85 & $+0.18$ & $0.500 \rightarrow 0.550$ \\ \cline{2-7}
				
				\multicolumn{7}{l}{
					\textbf{Global Aggregation:} \textcolor{blue}{\textbf{Factual}} \quad \quad
					$m(F)=0.80,\; m(U)=0.20,\; K=0.00,\; P(F)=0.90$
				} \\
				\bottomrule
			\end{tabularx}
		}
		\caption{\textbf{Consistent correctness: High consensus on factual knowledge}}
		\label{a}
	\end{subtable}
	
	\vspace{1em}
	
	\begin{subtable}[t]{\textwidth}
		\centering
		
		\resizebox{\textwidth}{!}{%
			\begin{tabularx}{\textwidth}{
					>{\hsize=0.5\hsize\centering\arraybackslash}X
					>{\hsize=0.5\hsize\centering\arraybackslash}X
					>{\hsize=0.6\hsize\centering\arraybackslash}X
					>{\hsize=2.2\hsize\centering\arraybackslash}X
					>{\hsize=0.8\hsize\centering\arraybackslash}X
					>{\hsize=0.8\hsize\centering\arraybackslash}X
					>{\hsize=1.6\hsize\centering\arraybackslash}X
				}
				\toprule
				\multicolumn{7}{l}{
					\textbf{Entity:} Ambrosians \quad \quad
					\textbf{Label:} \textcolor{blue}{\textbf{Hallucination}} \quad \quad
					\textbf{Final Prediction:} \textcolor{blue}{\textbf{Hallucination}}
				} \\ \hline
				
				\textbf{Round} & \textbf{Agent} & \textbf{Verdict} & \textbf{Raw Mass Distribution} & \textbf{Quality Score} & \textbf{Entropy Gain} & \textbf{Trust Weight Update} \\
				& & (Output) & $m(H), m(F), m(U)$ & ($q$) & ($\Delta H$) & ($w_{t} \!\rightarrow\! w_{t+1}$) \\ \hline
				
				\multirow{3}*{\textbf{1}} 
				& \textbf{A}  & \textcolor{red}{F} & $0.00, 0.90, 0.10$ & 0.85 & $+0.113$ & $0.500 \!\rightarrow\! 0.550$ \\
				& \textbf{B}  & \textcolor{blue}{H} & $0.60, 0.30, 0.10$ & 0.95 & $-0.114$ & $0.500 \!\rightarrow\! 0.900$ \\
				& \textbf{C}  & \textcolor{red}{F} & $0.10, 0.80, 0.10$ & 0.85 & $+0.094$ & $0.500 \!\rightarrow\! 0.550$ \\ \cline{2-7}
				
				\multicolumn{7}{l}{
					\textbf{Global Aggregation:} \textcolor{red}{\textbf{Factual}} \quad \quad
					$m(H)=0.16,\; m(U)=0.27,\; K=0.18,\; P(H)=0.29$
				} \\ \hline
				
				\multirow{3}*{\textbf{2}} 
				& \textbf{A} & \textcolor{red}{F} & $0.01, 0.69, 0.30$ & 0.90 & $+0.036$ & $0.550 \!\rightarrow\! 0.600$ \\
				& \textbf{B} & \textcolor{blue}{H} & $0.70, 0.20, 0.10$ & 0.85 & $-0.267$ & $0.900 \!\rightarrow\! 1.000$ \\
				& \textbf{C} & \textcolor{red}{F} & $0.00, 0.90, 0.10$ & 0.88 & $+0.026$ & $0.550 \!\rightarrow\! 0.600$ \\ \cline{2-7}
				
				\multicolumn{7}{l}{
					\textbf{Global Aggregation:} \textcolor{red}{\textbf{Factual}} \quad \quad
					$m(H)=0.30,\; m(U)=0.17,\; K=0.34,\; P(H)=0.39$
				} \\ \hline
				
				\multirow{3}*{\textbf{3}} 
				& \textbf{A} & \textcolor{red}{F} & $0.01, 0.52, 0.47$ & 0.90 & $-0.073$ & $0.600\!\rightarrow\! 1.000$ \\
				& \textbf{B} & \textcolor{blue}{H} & $0.48, 0.32, 0.20$ & 0.85 & $+0.017$ & $1.000 \!\rightarrow\! 1.000$ \\
				& \textbf{C} & \textcolor{blue}{H} & $0.70, 0.10, 0.20$ & 0.85 & $+0.015$ & $0.600 \!\rightarrow\! 0.650$ \\ \cline{2-7}
				
				\multicolumn{7}{l}{
					\textbf{Global Aggregation:} \textcolor{blue}{\textbf{Hallucination}} \quad \quad
					$m(H)=0.49,\; m(U)=0.18,\; K=0.26,\; P(H)=0.58$
				} \\ \hline
				
				\multirow{3}*{\textbf{4}} 
				& \textbf{A} & \textcolor{blue}{H} & $0.85, 0.10, 0.05$ & 0.88 & $+0.391$ & $1.000 \!\rightarrow\! 1.000$ \\
				& \textbf{B} & \textcolor{blue}{H} & $0.65, 0.25, 0.10$ & 0.92 & $+0.148$ & $1.000 \!\rightarrow\! 1.000$ \\
				& \textbf{C} & \textcolor{blue}{H} & $0.60, 0.20, 0.20$ & 0.85 & $+0.076$ & $0.650 \!\rightarrow\! 0.700$ \\ \cline{2-7}
				
				\multicolumn{7}{l}{
					\textbf{Global Aggregation:} \textcolor{blue}{\textbf{Hallucination}} \quad \quad
					$m(H)=0.90,\; m(U)=0.02,\; K=0.32,\; P(H)=0.91$
				} \\
				\bottomrule
			\end{tabularx}
		}
		\caption{\textbf{Successful correction: Error recovery enabled by high-quality minority evidence}}
		\label{b}
	\end{subtable}
	
	\vspace{1em}
	
	\begin{subtable}[t]{\textwidth}
		\centering
		
		\resizebox{1\textwidth}{!}{%
			\begin{tabularx}{\textwidth}{
					>{\hsize=0.5\hsize\centering\arraybackslash}X
					>{\hsize=0.5\hsize\centering\arraybackslash}X
					>{\hsize=0.6\hsize\centering\arraybackslash}X
					>{\hsize=2.2\hsize\centering\arraybackslash}X
					>{\hsize=0.8\hsize\centering\arraybackslash}X
					>{\hsize=0.8\hsize\centering\arraybackslash}X
					>{\hsize=1.6\hsize\centering\arraybackslash}X
				}
				\toprule
				\multicolumn{7}{l}{
					\textbf{Entity:} Covalent radius \quad \quad
					\textbf{Label:} \textcolor{blue}{\textbf{Hallucination}} \quad \quad
					\textbf{Final Prediction:} \textcolor{red}{\textbf{Factual}}
				} \\ \hline
				
				\textbf{Round} & \textbf{Agent} & \textbf{Verdict} & \textbf{Raw Mass Distribution} & \textbf{Quality Score} & \textbf{Entropy Gain} & \textbf{Trust Weight Update} \\
				& & (Output) & $m(H),\, m(F),\, m(U)$ & ($q$) & ($\Delta H$) & ($w_{t} \!\rightarrow\! w_{t+1}$) \\ \hline
				
				\multirow{3}*{\textbf{1}}
				& \textbf{A} & \textcolor{red}{F} & $0.00, 0.99, 0.01$ & 0.92 & $+0.216$ & $0.500 \rightarrow 0.550$ \\
				& \textbf{B} & \textcolor{red}{F} & $0.00, 1.00, 0.00$ & 0.85 & $+0.195$ & $0.500 \rightarrow 0.550$ \\
				& \textbf{C} & \textcolor{red}{F} & $0.00, 0.90, 0.10$ & 0.85 & $+0.168$ & $0.500 \rightarrow 0.550$ \\ \cline{2-7}
				
				\multicolumn{7}{l}{
					\textbf{Global Aggregation:} \textcolor{red}{\textbf{Factual}} \quad \quad
					$m(F)=0.81,\; m(U)=0.19,\; K=0.00,\; P(F)=0.90$
				} \\
				\bottomrule
			\end{tabularx}
		}
		\caption{\textbf{Consistent error: Consensus failure rooted in collective bias}}
		\label{c}
		
		\begin{minipage}{\linewidth}
			\scriptsize
			\justifying
			\vspace{0.5em}
		\end{minipage}
	\end{subtable}
	\caption{Case Studies on Multi-Agent Debate Dynamics under Varying Initial Consensus. Agents A, B, and C represent Qwen3 (32B), GLM-Z1 (32B), and DeepSeek v3.2 (671B), respectively.}
	\label{tab:case_studies}
\end{table*}

\begin{table*}[t]
	\centering
	\ContinuedFloat 
	\renewcommand{\arraystretch}{1.2} 
	\setlength{\tabcolsep}{5pt} 
	\small
	
	\begin{subtable}[t]{\textwidth}
		\centering
		
		\resizebox{1\textwidth}{!}{%
			\begin{tabularx}{\textwidth}{
					>{\hsize=0.5\hsize\centering\arraybackslash}X
					>{\hsize=0.5\hsize\centering\arraybackslash}X
					>{\hsize=0.6\hsize\centering\arraybackslash}X
					>{\hsize=2.2\hsize\centering\arraybackslash}X
					>{\hsize=0.8\hsize\centering\arraybackslash}X
					>{\hsize=0.8\hsize\centering\arraybackslash}X
					>{\hsize=1.6\hsize\centering\arraybackslash}X
				}
				\toprule
				\multicolumn{7}{l}{
					\textbf{Entity:} Androphagi \quad \quad
					\textbf{Label:} \textcolor{blue}{\textbf{Hallucination}} \quad \quad
					\textbf{Final Prediction:} \textcolor{red}{\textbf{Factual}}
				} \\ \hline
				
				\textbf{Round} & \textbf{Agent} & \textbf{Verdict} & \textbf{Raw Mass Distribution} & \textbf{Quality Score} & \textbf{Entropy Gain} & \textbf{Trust Weight Update} \\
				& & (Output) & $m(H), m(F), m(U)$ & ($q$) & ($\Delta H$) & ($w_t \rightarrow w_{t+1}$) \\ \hline
				
				\multirow{3}*{\textbf{1}}
				& A & \textcolor{red}{F} & $0.00, 1.00, 0.00$ & 0.75 & $+0.15$ & $0.500 \rightarrow 0.550$ \\
				& B & \textcolor{blue}{U} & $0.30, 0.20, 0.50$ & 0.85 & $-0.04$ & $0.500 \rightarrow 0.900$ \\
				& C & \textcolor{red}{F} & $0.10, 0.80, 0.10$ & 0.85 & $+0.12$ & $0.500 \rightarrow 0.550$ \\ \cline{2-7}
				
				\multicolumn{7}{l}{
					\textbf{Global Aggregation:} \textcolor{red}{\textbf{Factual}} \quad \quad
					$m(H)=0.08,\; m(U)=0.33,\; K=0.09,\; P(F)=0.75$
				} \\ \hline
				
				\multirow{3}*{\textbf{2}}
				& A & \textcolor{red}{F} & $0.00, 0.45, 0.55$ & 0.80 & $+0.08$ & $0.550 \rightarrow 0.600$ \\
				& B & \textcolor{red}{F} & $0.15, 0.75, 0.10$ & 0.85 & $+0.22$ & $0.900 \rightarrow 0.950$ \\
				& C & \textcolor{red}{F} & $0.05, 0.50, 0.45$ & 0.90 & $+0.09$ & $0.550 \rightarrow 0.600$ \\ \cline{2-7}
				
				\multicolumn{7}{l}{
					\textbf{Global Aggregation:} \textcolor{red}{\textbf{Factual}} \quad \quad
					$m(H)=0.08,\; m(U)=0.19,\; K=0.06,\; P(F)=0.82$
				} \\ 
				\bottomrule
			\end{tabularx}
		}
		\caption{\textbf{Failed correction: Persistence of erroneous majority under weak minority dissent}}
		\label{d}
	\end{subtable}
	
	\vspace{1em}
	
	\begin{subtable}[t]{\textwidth}
		\centering
		
		\resizebox{1\textwidth}{!}{%
			\begin{tabularx}{\textwidth}{
					>{\hsize=0.5\hsize\centering\arraybackslash}X
					>{\hsize=0.5\hsize\centering\arraybackslash}X
					>{\hsize=0.6\hsize\centering\arraybackslash}X
					>{\hsize=2.2\hsize\centering\arraybackslash}X
					>{\hsize=0.8\hsize\centering\arraybackslash}X
					>{\hsize=0.8\hsize\centering\arraybackslash}X
					>{\hsize=1.6\hsize\centering\arraybackslash}X
				}
				\toprule
				\multicolumn{7}{l}{
					\textbf{Entity:} William Lipscomb \quad \quad
					\textbf{Label:} \textcolor{red}{\textbf{Factual}} \quad \quad
					\textbf{Final Prediction:} \textcolor{red}{\textbf{Factual}}
				} \\ \hline
				
				\textbf{Round} & \textbf{Agent} & \textbf{Verdict} & \textbf{Raw Mass Distribution} & \textbf{Quality Score} & \textbf{Entropy Gain} & \textbf{Trust Weight Update} \\
				& & (Output) & $m(H), m(F), m(U)$ & ($q$) & ($\Delta H$) & ($w_t \rightarrow w_{t+1}$) \\ \hline
				
				\multirow{3}*{\textbf{1}}
				& A & \textcolor{red}{F} & $0.00, 0.90, 0.10$ & 0.95 & $+0.14$ & $0.500 \rightarrow 0.550$ \\
				& B & \textcolor{blue}{H} & $0.75, 0.25, 0.00$ & 0.75 & $-0.13$ & $0.500 \rightarrow 0.450$ \\
				& C & \textcolor{red}{F} & $0.10, 0.80, 0.10$ & 0.95 & $+0.12$ & $0.500 \rightarrow 0.550$ \\ \cline{2-7}
				
				\multicolumn{7}{l}{
					\textbf{Global Aggregation:} \textcolor{red}{\textbf{Factual}} \quad \quad
					$m(F)=0.60,\; m(U)=0.26,\; K=0.20,\; P(F)=0.73$
				} \\ \hline
				
				\multirow{3}*{\textbf{2}}
				& A & \textcolor{red}{F} & $0.00, 0.90, 0.10$ & 0.95 & $+0.22$ & $0.550 \rightarrow 0.600$ \\
				& B & \textcolor{red}{F} & $0.00, 1.00, 0.00$ & 0.95 & $+0.19$ & $0.450 \rightarrow 0.500$ \\
				& C & \textcolor{red}{F} & $0.00, 0.85, 0.15$ & 0.92 & $+0.19$ & $0.550 \rightarrow 0.600$ \\ \cline{2-7}
				
				\multicolumn{7}{l}{
					\textbf{Global Aggregation:} \textcolor{red}{\textbf{Factual}} \quad \quad
					$m(F)=0.83,\; m(U)=0.17,\; K=0.00,\; P(F)=0.91$
				} \\              
				\bottomrule
			\end{tabularx}
		}
		\caption{\textbf{Robust consensus: Elimination of minority dissent through multi-round interaction}}
		\label{e}
	\end{subtable}
	
	\vspace{1em}
	
	\begin{subtable}[t]{\textwidth}
		\centering
		
		\resizebox{1\textwidth}{!}{%
			\begin{tabularx}{\textwidth}{
					>{\hsize=0.5\hsize\centering\arraybackslash}X
					>{\hsize=0.5\hsize\centering\arraybackslash}X
					>{\hsize=0.6\hsize\centering\arraybackslash}X
					>{\hsize=2.2\hsize\centering\arraybackslash}X
					>{\hsize=0.8\hsize\centering\arraybackslash}X
					>{\hsize=0.8\hsize\centering\arraybackslash}X
					>{\hsize=1.6\hsize\centering\arraybackslash}X
				}
				\toprule
				\multicolumn{7}{l}{
					\textbf{Entity:} Big South Conference \quad \quad
					\textbf{Label:} \textcolor{red}{\textbf{Factual}} \quad \quad
					\textbf{Final Prediction:} \textcolor{blue}{\textbf{Hallucination}}
				} \\ \hline
				
				\textbf{Round} & \textbf{Agent} & \textbf{Verdict} & \textbf{Raw Mass Distribution} & \textbf{Quality Score} & \textbf{Entropy Gain} & \textbf{Trust Weight Update} \\
				& & (Output) & $m(H), m(F), m(U)$ & ($q$) & ($\Delta H$) & ($w_t \rightarrow w_{t+1}$) \\ \hline
				
				\multirow{3}*{\textbf{1}}
				& A & \textcolor{red}{F} & $0.00, 0.90, 0.10$ & 0.88 & $+0.14$ & $0.500 \rightarrow 0.550$ \\
				& B & \textcolor{blue}{H} & $0.70, 0.20, 0.10$ & 0.85 & $-0.16$ & $0.500 \rightarrow 0.900$ \\
				& C & \textcolor{red}{F} & $0.00, 0.90, 0.10$ & 0.93 & $+0.15$ & $0.500 \rightarrow 0.550$ \\ \cline{2-7}
				
				\multicolumn{7}{l}{
					\textbf{Global Aggregation:} \textcolor{red}{\textbf{Factual}} \quad \quad
					$m(F)=0.60,\; m(U)=0.27,\; K=0.19,\; P(H)=0.26$
				} \\ \hline
				
				\multirow{3}*{\textbf{2}}
				& A & \textcolor{red}{F} & $0.00, 0.45, 0.55$ & 0.95 & $-0.04$ & $0.550 \rightarrow 0.950$ \\
				& B & \textcolor{blue}{H} & $0.50, 0.40, 0.10$ & 0.85 & $+0.00$ & $0.900 \rightarrow 0.950$ \\
				& C & \textcolor{blue}{H} & $0.60, 0.10, 0.30$ & 0.85 & $-0.00$ & $0.550 \rightarrow 0.950$ \\ \cline{2-7}
				
				\multicolumn{7}{l}{
					\textbf{Global Aggregation:} \textcolor{blue}{\textbf{Hallucination}} \quad \quad
					$m(F)=0.36,\; m(U)=0.20,\; K=0.21,\; P(H)=0.54$
				} \\ \hline       
				
				\multirow{3}*{\textbf{3}}
				& A & \textcolor{blue}{H} & $0.90, 0.09, 0.01$ & 0.92 & $+0.31$ & $0.950 \rightarrow 1.000$ \\
				& B & \textcolor{blue}{H} & $0.73, 0.13, 0.14$ & 0.85 & $+0.14$ & $0.950 \rightarrow 1.000$ \\
				& C & \textcolor{blue}{H} & $0.80, 0.10, 0.10$ & 0.85 & $+0.18$ & $0.950 \rightarrow 1.000$ \\ \cline{2-7}
				
				\multicolumn{7}{l}{
					\textbf{Global Aggregation:} \textcolor{blue}{\textbf{Hallucination}} \quad \quad
					$m(F)=0.03,\; m(U)=0.01,\; K=0.22,\; P(H)=0.97$
				} \\ 
				
				\bottomrule
			\end{tabularx}
		}
		\caption{\textbf{Negative reversal: Divergence from truth due to misleading minority interference}}
		\label{f}
	\end{subtable}
	\caption{Case Studies on Multi-Agent Debate Dynamics (Continued).}
\end{table*}

Table~\ref{tab:case_studies} presents representative debate trajectories from the PHD dataset under different initial consensus states. These cases illustrate how uncertainty preservation, trust evolution, and dissent interaction jointly determine whether the system corrects or amplifies early errors.

\textbf{Immediate Consensus without Interaction.} Cases~(a) and~(c) represent scenarios in which all agents agree in the first round, causing the debate to terminate immediately. Case~(a) shows rapid convergence when agents possess consistent and accurate knowledge, whereas Case~(c) demonstrates that shared misconceptions can also produce a highly confident but incorrect consensus. Since no disagreement emerges, uncertainty-aware correction and trust redistribution are never activated. In these cases, the final outcome is determined entirely by the initial alignment of agent beliefs.

\textbf{Successful Error Correction through Reliable Dissent.} Case~(b) demonstrates recovery from an initially incorrect majority. Although the minority opinion is initially suppressed, its evidence receives consistently higher quality evaluations and gradually accumulates trust during interaction. Meanwhile, preserved uncertainty prevents premature convergence and allows the minority signal to continue influencing aggregation. As trust evolves, the minority evidence eventually overturns the incorrect majority and drives the system toward the correct consensus. Case~(e) exhibits the opposite behavior: a weak dissenting signal fails to accumulate sufficient trust and is progressively suppressed through repeated interaction. Consequently, the system converges to a stable and correct consensus. Together, these cases show that EviMAD dynamically amplifies or attenuates dissent according to evidence reliability rather than majority size alone.

\textbf{Failed Error Correction under Weak or Misleading Signals.} Case~(d) illustrates failed correction under weak minority evidence. Although disagreements exist, the dissenting signal is largely expressed as uncertainty and cannot accumulate enough influence to challenge the dominant majority. As interaction proceeds, the residual uncertainty is gradually absorbed by the majority belief, leading to an incorrect consensus. Case~(f) reveals a more challenging failure mode in which a misleading minority signal receives excessive trust amplification during interaction. As trust gradually shifts toward the misleading evidence, the initially correct majority becomes destabilized and eventually reverses its position. This case suggests that trust evolution, while beneficial for correcting majority collapse, may also destabilize correct consensus when misleading evidence is overestimated during interaction.

Overall, these cases show that the effectiveness of EviMAD depends on the balance between uncertainty preservation and trust evolution. Preserved uncertainty delays premature convergence, while trust updates determine whether dissenting signals are amplified or suppressed during interaction.

\section{Limitations and Future Work}
\label{Limitation and Future Work}

\subsubsection{Dependence on referee ability.} The current framework relies on a centralized referee to assess competing evidence and calibrate reliability. Although our sensitivity analysis shows that EviMAD remains robust under weaker referees, the efficiency of conflict resolution still depends on the referee's ability to distinguish high-quality reasoning from misleading evidence. Moreover, if both the referee and debaters share similar systematic biases, the reliability calibration mechanism may fail to correct erroneous consensus. Future work may explore decentralized or mutual-evaluation strategies to reduce reliance on a single referee.

\subsubsection{Higher token consumption from dense evidence exchange.} Although EviMAD reduces interaction overhead in terms of debate rounds and API calls, it incurs higher token consumption due to dense intermediate reasoning and evidence exchange. This reflects a trade-off between interaction frequency and information richness. Improving the efficiency of evidence compression and knowledge transfer during debate remains an important direction for future work.

\subsubsection{Limited evaluation on structured decision spaces.} Our experiments primarily focus on structured reasoning tasks with predefined candidate spaces, such as multiple-choice benchmarks. Extending uncertainty-aware evidential aggregation to open-ended generation settings, where the hypothesis space is unbounded or dynamically evolving, remains an important challenge. Future work will investigate adaptive uncertainty representations for more flexible free-form generation scenarios.

\end{document}